\RequirePackage[T1]{fontenc}

\documentclass[10pt,twocolumn,letterpaper]{article}

\usepackage[pagenumbers]{cvpr}      %

\usepackage{microtype}

\usepackage{booktabs}
\usepackage{multirow}
\usepackage{array}
\usepackage{amsmath,amssymb}
\usepackage{graphicx}
\newcommand{\type}[1]{\textit{#1}}

\definecolor{cvprblue}{rgb}{0.21,0.49,0.74}
\usepackage[pagebackref,breaklinks,colorlinks,allcolors=cvprblue]{hyperref}

\title{Can Vision-Language Models Follow the References in Architectural Drawings? A Benchmark of Grounded Links}

\author{Kamil Sabbagh$^{1}$ \quad Anastasia Volkova$^{2}$ \quad Bayar Pak$^{1}$ \quad Anastasia Antsiferova$^{2}$\\
Arina Chumachenko$^{3}$ \quad Valentin Khrulkov$^{2}$ \quad Andrey Kuznetsov$^{1,2}$\\[4pt]
$^{1}$Innopolis University \quad $^{2}$FusionBrain Lab \quad $^{3}$Sberbank
}

\begin{document}
\maketitle
\begin{abstract}
Drawing sets are read by following links: a dimension gives the distance between two elements, a code names a door, a callout bubble opens a detail on another sheet. No drawing benchmark scores such links with boxes at both ends.
\begin{figure}[t]
\centering
\includegraphics[width=\columnwidth]{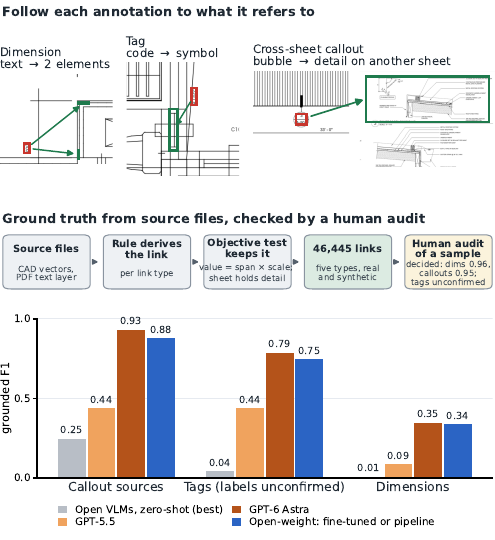}
\caption{The benchmark in one view: tasks on real items, ground truth, and grounded F1 on held-out data (95 drawing-disjoint CAD blocks, covered links, whole element; 20 sheet projects). GPT models get the pipelines' side information (sheet index, drawing scale). The open-weight systems shown need no external API. The tag labels are not yet audit-confirmed (Sec.~\ref{sec:derivation}).}
\label{fig:teaser}
\end{figure}
We present one. Links are derived by rules from source files, on a CAD tier (Chinese metric plans) and a PDF tier (US bid sets), and kept only if they pass an objective test of the printed value, code width or referenced sheet; a synthetic tier adds links known by construction: 46{,}445 links of five types. We do not aim to beat the frontier model; we measure it against open-weight systems that run on-premise, since many drawings are confidential and some may not leave the premises. Open VLMs prompted zero-shot on the whole image fail (at most 0.04 on CAD links, 0.25 on callouts). On callout sources of PDFs with a text layer, a detector-plus-reader pipeline (0.88) beats GPT-5.5 by 0.44 [0.15, 0.57] and is not separated from GPT-6 Astra given the sheet index (0.93; one run, contamination not excluded). Dimensions stay unsolved: on covered links of 95 drawing-disjoint blocks, geometry reaches 0.34 and Astra given the scale 0.35 when the whole element must be boxed, and Astra leads (0.63 against 0.39) under a post-hoc rule that a box need only centre on the line. The target figure of a cross-sheet reference has no definition in the file, and its ground-truth tier moves Astra's two-call chain from 0.60 to 0.87. The tests check the source end of a link, not its target, so we audited a sample by hand: three annotators mark 0.955 of 290 decided dimension links correct (0.79 counting unsure) and, almost entirely from one annotator, 0.95 of callout sources and 0.85 of figure boxes; CAD tags (0.20) and the synthetic types stay unconfirmed. Links, protocol and systems are released; sheet renders await permission.
\end{abstract}

\section{Introduction}
\label{sec:intro}

A construction drawing set is a network of references: a dimension number means something only through the two elements whose distance it states, a door code through the symbol it names, a callout bubble through the detail it opens on another sheet. We call these relations \emph{links} and ask whether current vision models recover them from rendered images.

\paragraph{Problem formulation.}
The input is a drawing image: a context-free 10\,m $\times$ 10\,m block of a CAD floor plan, or a sheet of a multi-sheet set with the other sheets of that set. The output is a set of typed, grounded links, triples (source, type, target): the source is annotation text located by a box; the target is the element the text refers to, located by a box on the same image or, for cross-sheet references, on another sheet. We study two tasks (Fig.~\ref{fig:teaser}). \textbf{Task~1, across sheets:} a callout bubble reading ``3 / A-501'' refers to the figure of detail~3 on sheet A-501; a system must find and read the bubble, resolve the sheet name to a page of the set, and box the figure on that page. \textbf{Task~2, within one image:} a dimension text spans two elements (\type{measures}), a tag code names a door or window symbol (\type{tags}), a room name labels a room (\type{labels}), and a note with a leader annotates an element (\type{annotates}).

\paragraph{Why a new benchmark.}
Recent drawing benchmarks~\cite{aecvbench,mechvqa,aecbench,enginuity} ask questions about single images or score an agent pass/fail on injected errors; none scores the recovery of typed links in drawings with boxes at both ends (Sec.~\ref{sec:related}). The obstacle is ground truth: hand annotation of relations at this scale is slow and of unknown accuracy. The source files carry the relations implicitly (dimension and extension lines and layer names in CAD; text layer, title blocks and detail titles in a PDF set), so we derive links by rules and keep a link only if it passes an \emph{objective test separate from the rule}, such as a printed dimension equalling the drawn span times the scale (Sec.~\ref{sec:derivation}). A synthetic tier adds two link types no real source we found supports. Rules, not annotators, produce the labels (an annotator's question led us to revise the dimension rule twice, Sec.~\ref{sec:derivation}). No model labels anything except at one end: the figure of a cross-sheet detail has no definition in the file, so two models box it blind and only their agreement counts. The result is 46{,}445 objectively tested links of five types with frozen test splits and a frozen scorer (Sec.~\ref{sec:benchmark}).

\paragraph{Findings.}
On these splits we compare vision--language models (VLMs) prompted zero-shot (eight open models and two closed frontier models), the open models fine-tuned on the derived links, and ground-and-link pipelines (Sec.~\ref{sec:systems}). (1)~\emph{Prompted open VLMs do not ground these links.} Under one exhaustive-JSON prompt over the whole image (1.6 or 4\,MP, no crops or tiles) they reach at most 0.041 F1 on the CAD types on the drawing-disjoint blocks and 0.25 on callouts. (2)~\emph{A newer frontier model does.} GPT-6 Astra reaches 0.880 on callout sources and 0.788 on covered tags, against 0.394 and 0.441 for GPT-5.5 (one run of an unpinned model alias, contamination not excluded). (3)~\emph{Open-weight systems that run on-premise are not separated from it.} A pipeline with a fine-tuned 7B reader reaches 0.878 on callout sources ($-0.07$ [$-0.21$, 0.02] with the same index), explicit geometry 0.340 on dimensions ($-0.01$ [$-0.13$, 0.11] given the scale), and a fine-tuned 32B 0.747 on covered tags ($-0.04$ [$-0.13$, 0.07]), whose labels one annotator rated 0.195 (unconfirmed). They beat GPT-5.5 on callout sources and covered tags, and on dimensions only when the whole element must be boxed ($+0.04$ [$-0.05$, 0.14] under the centre rule). (4)~\emph{Dimensions stay unsolved:} no image-input system exceeds 0.35 on the disjoint blocks, and under a post-hoc centre rule Astra given the scale leads (0.626 against 0.392). (5)~\emph{The target figure is a matter of definition:} its ground-truth tier moves one system by up to 0.41 and Astra's two-call chain by 0.27 (0.598 to 0.870).

\paragraph{Contributions.}
We propose no new model and do not aim to beat the frontier: we measure it against open-weight systems, the option when confidential drawings cannot go to a commercial API. Our contributions are a benchmark of grounded relations in drawing sets whose ground truth comes from the source files and objective tests, with frozen splits and scorer; same-split reference results with intervals for zero-shot, fine-tuned and ground-and-link systems, including two frontier models, which locate the open problems in dimensions and the figure definition; an explicit treatment of ground truth for the target end of cross-sheet references; and a dated log of our predictions and what failed (summarised in the supplement). A human audit supports three of six link kinds (Sec.~\ref{sec:derivation}).

\section{Related work}
\label{sec:related}

\paragraph{Drawing benchmarks.}
AECV-Bench~\cite{aecvbench} evaluates VLMs on 120 floor plans by counting and on 192 question--answer pairs over 21 drawings; it argues that drawings are graphs of entities and relations, tests relations only at room level, and every question is answerable from one image. MechVQA~\cite{mechvqa} covers 3{,}281 mechanical drawings with 20{,}778 questions in ten tasks; its dimension-and-annotation task asks which feature a dimension refers to, answered by name, within one image. AEC-Bench~\cite{aecbench} is the closest to our Task~1: 196 agent tasks on real multi-sheet sets, 89 cross-sheet, built by injecting edits and scored pass/fail; it measures whether an agent notices a broken reference, not whether a model recovers it. Enginuity~\cite{enginuity} derives callout-to-parts-table links from the manuals' own tables, the same derivation idea as ours, on one diagram image and without boxes. Table~\ref{tab:related} (supplement) shows the gap: no drawing benchmark scores link recovery per type with boxes at both ends across a set's sheets.

\paragraph{Classical drawing analysis.}
Recognising dimension sets in vectorised engineering drawings~\cite{daslangrana1997}, converting drawings to CAD~\cite{doriwenyin1999} and analysing architectural drawings and floor plans~\cite{lu2007arch,ahmed2011floorplans} date from 1997 to 2011, and our dimension branch follows that line; new here are raster input, benchmark-scale ground truth with an objective test per link, and a same-split comparison with VLMs.

\paragraph{Datasets with relational structure.}
FloorPlanCAD~\cite{floorplancad} and the later ArchCAD-400K~\cite{archcad} label primitives and instances in vector CAD; the official FloorPlanCAD~v2 release keeps text and layer names, from which our CAD tier derives links, and its drawings carry Chinese text. ParaCAD, the benchmark released with PHT-CAD~\cite{paracad}, publishes dimension-to-primitive links for synthetic mechanical sketches and SketchGraphs~\cite{sketchgraphs} dimensional constraints with entity references; both are vector-only and mechanical, the nearest prior art for our \type{measures} type. ResPlan~\cite{resplan} provides 17{,}000 vector residential plans under a permissive licence and is the base of our synthetic tier. Outside drawings, the form-understanding datasets FUNSD~\cite{funsd} and XFUND~\cite{xfund,layoutxlm} link boxed entities, and XFUND scores the links with F1, the convention our per-type grounded F1 follows.

\paragraph{Parsing drawings and documents.}
Floor-plan parsing recovers walls, rooms and icons from rasters~\cite{raster2vec,deepfloorplan} without relations; symbol spotting on vector CAD~\cite{sympoint,sympointv2,cadtransformer,gatcadnet,cadspotting} localises instances and enters as a vector-input baseline through our tag linker. Document models~\cite{layoutlmv3,donut,kosmos25,florence2} read and lay out text; grounded VLMs~\cite{kosmos2,shikra,ferret} answer with boxes inside text, our answer schema; detector-plus-reader designs for engineering drawings~\cite{icieahybrid,digitizepid} resemble our callout system; document and grounding benchmarks under one protocol~\cite{omnidocbench,mcbench,docvqa} are our template. Our rules follow the US National CAD Standard~\cite{ncs} and GB/T 50001~\cite{gbt50001}.

\section{Benchmark}
\label{sec:benchmark}

\begin{figure*}[t]
\centering
\includegraphics[width=\textwidth]{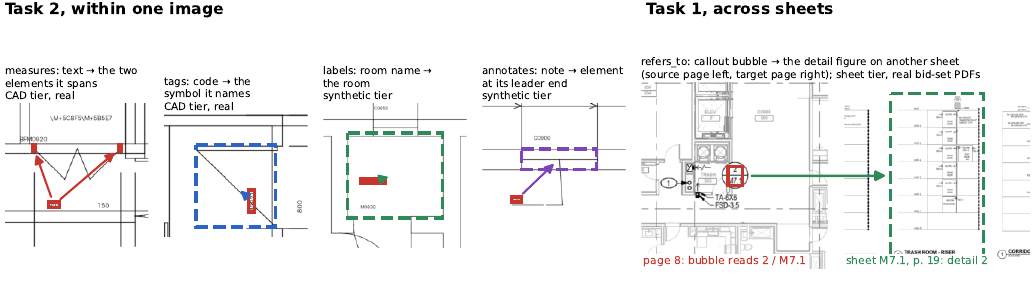}
\caption{The five link types on benchmark items (red: source text or bubble; dashed: derived target; arrow: the link). Task~2 links stay within one image: a dimension text and the two elements it spans, a tag code and the symbol it names (CAD tier, real), a room name and its room, a note and the element at the end of its leader (synthetic tier). Task~1 crosses sheets: a callout bubble and the figure of the detail it names on another sheet of the set (sheet tier, real).}
\label{fig:linktypes}
\end{figure*}

\subsection{Three tiers, one derivation principle}
\label{sec:derivation}
Fig.~\ref{fig:linktypes} shows an instance of each type; Task~1 is scored at the \emph{source end} (bubble box, sheet, detail number) and at \emph{both ends} (plus the figure box on the target page). The two real tiers follow one principle (Fig.~\ref{fig:construction}, supplement): derive candidate links from the source file by rules, then keep only those that pass an objective test the rule does not use. Anything the rule cannot resolve unambiguously produces no link (one annotation text, at most one link), a scoping decision made for precision; coverage is reported separately (supplement).

\textbf{CAD tier (real).} FloorPlanCAD~v2~\cite{floorplancad} provides 15{,}460 SVG blocks of 10\,m $\times$ 10\,m with per-primitive layers, instance identifiers and text, drawn to the Chinese convention~\cite{gbt50001}. For \type{measures} the rule follows the dimension text to the dimension-layer segment parallel to it, along the extension lines at its ends to the line each points at (the nearest labelled primitive or grid line on the extension line's axis, else the nearest labelled primitive); the test checks that the printed value equals the drawn span times the drawing scale within 3\,\%; a value that happens to match another span on a candidate dimension line also passes (2\,\% of the 7{,}557 test dimensions, 13 of the 404 scored). For \type{tags} the rule matches a code such as M1222 to the nearest class-compatible door or window instance; the test checks that the width encoded in the code equals the drawn width within 12\,\%. On the test split 7{,}557 of 8{,}109 derived dimension links and 3{,}607 of 4{,}014 tag links pass (93\,\% and 90\,\%). Passing dimension links cover 14\,\% of the dimension texts. The tag test can pass a wrong neighbour for 3\,\% of the 3{,}607 test tags (5 of the 219 scored, 2\,\%).
\textbf{Sheet tier (real).} Of the 105 unique public bid-set PDFs referenced by AEC-Bench~\cite{aecbench}, drawn to the US convention~\cite{ncs}, the 81 with a text layer form the multi-sheet tier; the 24 scanned sets carry no links. The rule reads a bubble as a one- or two-digit word over a sheet-identifier word inside one circle, builds a \emph{set index} from the title blocks (identifier $\to$ page) and a detail index from the large-font integers on each page; the test accepts a link only if the named sheet exists and holds that detail. Pooled over all sets 1{,}690 links pass and 1{,}996 fail (77\,\% on a nine-set pilot); a candidate fails when its code is not a sheet of the set (32\,\% of failures) or the sheet lacks the detail number (68\,\%). The test checks the consistency of what was read, not the reading: for 451 of the 552 test callouts a sheet identifier one character away also holds that detail number, so such a misread passes.
\textbf{Synthetic tier.} ResPlan~\cite{resplan} geometry (300 training and 100 test plans) is rescaled to the CAD convention, cut into 100-unit blocks and rendered in the same style with constructed dimension chains, tags, room names and leader notes; links are known by construction and the CAD tests re-run on them with zero failures. The tier is the only source of \type{labels} and \type{annotates}; its 2{,}889 test \type{measures} are a stress subset outside the evaluation.

\textbf{What is not a link here.} Section and elevation markers (16\,\% pre-filter precision under their test), keynotes, grid references, revision marks and schedule rows (63 links in one project, too few to evaluate) have no usable objective test in our sources. All are outside the benchmark and enter no score.

\textbf{What a passing link guarantees.} A passing link is right up to the tolerance of its test and the correctness of the source file. The tests check the source end (value, code width, sheet), not which element a link points to. Our registered rule kept a type only if its pass rate reached 95\,\%; none did, and we ship the passing links at the rates above. The scored dimension targets were revised twice after an annotator's question, with earlier scores known but from geometry and renderings only (supplement); the bulk manifest and the fine-tuning data keep the earlier targets. We write ``objectively tested'', not ``validated''.

\textbf{Human audit.} Annotators judged a sample of the test links (Table~\ref{tab:audit}, supplement); we report the share every annotator marks correct, unsure excluded. Three annotators saw 366 of the 404 scored dimension links (38 that fail a later parallel check were not shown); of the 351 shown with their scored targets they decided 290: 0.955 (0.789 counting unsure as wrong; $\kappa$ 0.09--0.23). One annotator gave nearly all answers on the other kinds: 0.949 for callout sources, 0.846 for figure boxes, 0.69--0.75 for the synthetic types and 0.195 for CAD tags. That first pass also rejected the earlier dimension targets (0.189), including many links whose target never changed. Tags and the synthetic types fall under our registered 0.80 line; resting on one annotator, they are flagged as unconfirmed rather than withheld.

\textbf{Release.} Links, splits, scorer, prompts, reference systems, raw outputs and the audit tool are released (annotations CC~BY-NC-SA~4.0, code MIT). FloorPlanCAD drawings are rebuilt from the official archive by script; the bid-set PDFs come by URL manifest, with page renders pending the AEC-Bench authors' permission (supplement).

\subsection{Ground truth for the target figure}
\label{sec:tiers}
The text layer locates a detail's title, not the extent of the drawing above it. A first ground truth (T0) took the layout cell around the title, bounded by rule lines and page margins; it covers 1{,}271 of 1{,}690 links (0.752) and is a cell, not the drawing. We therefore had two models (GPT-5.5 and Qwen3-VL-32B) box \emph{every} figure on each target page, blind to the callouts, and assigned a figure to detail $n$ when its title box lies inside or just below it. Of 633 titles boxed by both, 327 agree at IoU $\geq 0.7$ (52\,\%); the model-defined agreement tier T1 covers 230 of the 434 test links with a target page, the single-model tiers T2 and T3 cover 434 and 432. A spot check found at least 4 of 10 disagreements under T1 to be title-number mis-assignments from the set index; the fix is open; a human tier T4 (60 pages) is prepared but not yet annotated.

\subsection{Splits and frozen test sets}
\label{sec:splits}
Table~\ref{tab:counts} (supplement) gives the counts per split. The 150 CAD test blocks (404 \type{measures}, 219 \type{tags}) were drawn at random from the test-split blocks with a passing link, the 2{,}000 training blocks from the train split (supplement). FloorPlanCAD cuts several blocks from one drawing: 146 of the 150 test blocks have a sibling block in the training archive, and 55 share a drawing with the 2{,}000-block training export, so the 95 drawing-disjoint blocks are the primary CAD number and the 150 stand beside it. Seven of the 95 share a drawing with the development blocks used for the pipeline's threshold; removing them changes little (supplement). The sheet tier is split by project: 20 held-out projects, 119 pages, 552 callouts (434 with a target page); the largest two hold 22\,\% and 16\,\%. Model selection used validation projects and development blocks, with one exception: the eight registered dimension-matcher variants were scored on the test blocks under kill lines fixed before each run (Sec.~\ref{sec:results_ablation}); the scorer was frozen by hash before the tier and localiser experiments.

\subsection{Metric and protocol}
\label{sec:metric}
\textbf{Matching.} A predicted link is correct if its type and source text string match, its source box overlaps the ground-truth text box at IoU $\geq 0.5$, and its target matches. A symbol, room or figure box matches at IoU $\geq 0.5$. For a dimension, each predicted target must match one of the two ground-truth target lines (walls 44\,\%, grid axes 35\,\% of the 7{,}557 test-split links' ends, earlier targets): a predicted box up to 80\,px thick is read as a line along its longer side, which must have the segment's orientation, lie within 6\,px of it or contain it, overlap at least half of its length and be about twice as long at most. A fragment thus earns no credit (a rule adopted after first results), and a VLM's thick box is not penalised. For a callout, detail number, sheet and resolved page must match. Matching is one-to-one by maximum bipartite matching.

\textbf{Covered-only scoring.} On the CAD tier a prediction on a text with no passing link is neither rewarded nor penalised, because the ground truth covers only 14\,\% of dimension texts (19\,\% on the test blocks); full-image scores, whose precision is a lower bound, are in the supplement.

\textbf{Reporting.} We report F1 with precision and recall per type, never a macro average, with 95\,\% bootstrap intervals over blocks (CAD) or projects (sheets); a margin is the mean and interval of paired differences on the same resamples. Trained systems report three seeds (mean $\pm$ sample sd, interval of the seed mean); systems with no training and greedy decoding are deterministic and run once ($^\dagger$); closed API models ran once ($^\ddagger$). The scorer is frozen and hashed, and one script produces every number in this paper from its output.

\section{Systems compared}
\label{sec:systems}

Every system receives rendered images: CAD blocks at 2{,}000\,px, sheets at 3{,}600\,px on the long side, plus the set's other pages for Task~1. The pipeline sees the full image; the closed models are sent the full PNG, and a 40-call probe shows GPT-5.5 answers in that image's pixels (supplement); the open VLMs run under a pixel budget that downsamples a block to about 1{,}270\,px unless marked 4\,MP (supplement).

\paragraph{A. Zero-shot VLMs.}
One frozen prompt per link type describes the link, the image size and a JSON answer schema with pixel boxes, asked once over the whole image (supplement). Open models: Qwen2.5-VL 7B and 72B~\cite{qwen25vl}, Qwen3-VL from 4B to 235B~\cite{qwen3vl}, Molmo2-8B~\cite{molmo2}, and MechVL-4B~\cite{mechvqa}, a mechanical-drawing fine-tune of Qwen3-VL-4B. Closed models: GPT-5.5 and GPT-6 Astra (an unpinned OpenRouter alias, accessed 2026-11-04), temperature~0, once each; the Astra arms were added after the other systems' runs and were not pre-registered. Endpoints, settings and coordinate conventions are in the supplement. Both are also run with the drawing scale (dimensions) or the set's sheet index (callouts) in the prompt, the side information the pipeline uses.

\paragraph{B. Fine-tuned VLMs.}
Qwen2.5-VL-7B and Qwen3-VL-32B receive LoRA adapters~\cite{lora} (rank 16, two epochs, recipe fixed a priori; supplement) trained on the derived training links of 2{,}000 CAD blocks and 166 sheet pages, one example per image and link type with the same prompt and answer schema, loss on the answer only, at a 4\,MP budget; three seeds each; evaluation blocks excluded. The sheet pages follow an earlier split, so 10 of the 119 test pages are among them. Recipe and answer schema were not tuned.

\paragraph{C. Ground-and-link pipeline.}
The pipeline detects the annotation text, grounds candidate targets, and links under one structural constraint: one annotation text, one link. Its text stage is Florence-2-large~\cite{florence2} with region OCR on 700-px tiles (box recall 0.906 on 9{,}567 rendered CAD texts). \emph{Dimensions:} following the classical dimension-set rule~\cite{daslangrana1997}, LSD segments~\cite{lsd} on the text-masked render; a small CNN labels each segment dimension line or element; candidate pairs are the elements reached through perpendicular extension lines at the ends of the dimension line under the text, kept if their span is within 35\,\% of the printed value; an MLP on 30 geometric features scores each pair, one link per text above a threshold; predicted walls are extended along collinear segments across gaps of up to 32\,px. \emph{Tags:} a Faster R-CNN~\cite{fasterrcnn} at 1{,}333\,px trained on the 2{,}000 training blocks detects door and window symbols; a code links to the nearest class-compatible one. \emph{Callouts, source end:} a one-class CenterNet-style detector~\cite{centernet} on 1{,}024-px tiles finds bubbles; a reader (an OCR vote checked by a learned CRNN sheet head) returns detail number and sheet identifier; the set index, built at inference from the text layer of the title blocks (so the system needs a text layer), resolves the identifier to a page and requires that detail $n$ is a title there; detections centred on a title box are dropped. \emph{Callouts, target end:} a Faster R-CNN figure localiser on the resolved page with title-number assignment, trained on the T0 cells of training projects or on 2{,}012 model-made figure boxes of 514 training pages; an RT-DETR~\cite{rtdetr} on the 737 boxes is the alternative. \emph{Hybrid:} the same grounding with the reader replaced by Qwen2.5-VL-7B with a LoRA adapter trained on 940 training-page bubble crops to read detail number and sheet identifier from a 448-px crop.

\paragraph{D. Two-call VLM chains and oracle lines.}
To test whether the pipeline's advantage on Task~1 is only its structure, GPT-5.5 and Qwen3-VL-32B get the same two stages: find and read the bubbles with the set index in the prompt, then draw the region of detail~$n$ on the resolved page; we also let each model draw only the region while the hybrid supplies the grounding. Two systems with privileged input bound the pipeline family given perfect geometry: a public vector-input symbol spotter, SymPointV2~\cite{sympointv2}, through our tag linker, and the pipeline's own linker on the true SVG primitives with and without their layer roles.

\section{Results}
\label{sec:results}

\subsection{Task 1: callouts across sheets}
\label{sec:results_task1}

\begin{table*}[t]
\centering\small
\setlength{\tabcolsep}{4pt}
\resizebox{\textwidth}{!}{\begin{tabular}{@{}lccccc@{}}
\toprule
System & Source F1 [95\,\% CI] & P / R & Both ends, T0 (434) [CI] & T1 (230, model-agreed) & T2 (434, GPT-5.5 boxes) \\
\midrule
Qwen3-VL-32B zero-shot, 4\,MP; two-call for both ends$^{\dagger}$ & 0.247\,{\scriptsize [0.15, 0.37]} & 0.36 / 0.19 & 0.124\,{\scriptsize [0.07, 0.20]} & 0.161\,{\scriptsize [0.10, 0.23]} & 0.189\,{\scriptsize [0.12, 0.26]} \\
GPT-5.5 zero-shot$^{\ddagger}$ & 0.394\,{\scriptsize [0.30, 0.58]} & 0.37 / 0.42 & -- & -- & -- \\
GPT-5.5 $+$ sheet index; two-call for both ends$^{\ddagger}$ & 0.439\,{\scriptsize [0.34, 0.61]} & 0.42 / 0.46 & 0.210\,{\scriptsize [0.15, 0.31]} & 0.280\,{\scriptsize [0.23, 0.39]} & 0.350\,{\scriptsize [0.29, 0.47]} \\
GPT-6 Astra zero-shot$^{\ddagger}$ & 0.880\,{\scriptsize [0.82, 0.94]} & 0.80 / 0.98 & -- & -- & -- \\
GPT-6 Astra $+$ sheet index; two-call for both ends$^{\ddagger}$ & \textbf{0.933\,{\scriptsize [0.88, 0.99]}} & 0.89 / 0.98 & 0.598\,{\scriptsize [0.40, 0.78]} & \textbf{0.870\,{\scriptsize [0.81, 0.96]}} & 0.848\,{\scriptsize [0.80, 0.90]} \\
Qwen2.5-VL-7B fine-tuned (both tiers, 4\,MP; seed 0) & 0.007\,{\scriptsize [0.00, 0.03]} & 0.01 / 0.01 & 0.000 & -- & -- \\
Pipeline: bubble detector $+$ OCR reader $+$ cell-trained localiser & 0.720\,{\scriptsize$\pm$}0.018\,{\scriptsize [0.56, 0.85]} & 0.97 / 0.57 & 0.583\,{\scriptsize$\pm$}0.033\,{\scriptsize [0.38, 0.77]} & 0.575\,{\scriptsize$\pm$}0.040\,{\scriptsize [0.36, 0.81]} & 0.519\,{\scriptsize$\pm$}0.034\,{\scriptsize [0.34, 0.70]} \\
Hybrid: pipeline grounding $+$ fine-tuned 7B reader; both ends with: & 0.878\,{\scriptsize$\pm$}0.006\,{\scriptsize [0.74, 0.93]} & 0.94 / 0.82 &  &  &  \\
\quad localiser trained on T0 cells &  &  & 0.685\,{\scriptsize$\pm$}0.056\,{\scriptsize [0.53, 0.81]} & 0.658\,{\scriptsize$\pm$}0.039\,{\scriptsize [0.47, 0.79]} & 0.616\,{\scriptsize$\pm$}0.030\,{\scriptsize [0.45, 0.72]} \\
\quad localiser trained on 737 agreement boxes &  &  & 0.410\,{\scriptsize$\pm$}0.012\,{\scriptsize [0.26, 0.53]} & 0.780\,{\scriptsize$\pm$}0.037\,{\scriptsize [0.61, 0.87]} & 0.653\,{\scriptsize$\pm$}0.025\,{\scriptsize [0.51, 0.74]} \\
\quad localiser trained on 2{,}012 model-made boxes &  &  & 0.528\,{\scriptsize$\pm$}0.015\,{\scriptsize [0.32, 0.70]} & 0.827\,{\scriptsize$\pm$}0.042\,{\scriptsize [0.69, 0.89]} & 0.768\,{\scriptsize$\pm$}0.026\,{\scriptsize [0.63, 0.85]} \\
\quad RT-DETR localiser (737 boxes) &  &  & 0.353\,{\scriptsize$\pm$}0.053\,{\scriptsize [0.18, 0.51]} & 0.623\,{\scriptsize$\pm$}0.112\,{\scriptsize [0.50, 0.72]} & 0.573\,{\scriptsize$\pm$}0.095\,{\scriptsize [0.44, 0.66]} \\
\quad GPT-5.5 draws the region (one frontier call per query) &  &  & 0.549\,{\scriptsize$\pm$}0.004\,{\scriptsize [0.36, 0.69]} & 0.860\,{\scriptsize$\pm$}0.012\,{\scriptsize [0.74, 0.91]} & 0.816\,{\scriptsize$\pm$}0.005\,{\scriptsize [0.70, 0.87]} \\
\quad Qwen3-VL-32B draws the region &  &  & 0.414\,{\scriptsize$\pm$}0.005\,{\scriptsize [0.27, 0.55]} & 0.819\,{\scriptsize$\pm$}0.009\,{\scriptsize [0.71, 0.86]} & 0.736\,{\scriptsize$\pm$}0.004\,{\scriptsize [0.62, 0.81]} \\
\bottomrule
\end{tabular}
}
\caption{Task~1 on the 20 held-out projects (119 pages, 552 callouts), grounded F1, frozen scorer; brackets are 95\,\% project-cluster intervals of the seed mean; $\pm$ sd over three seeds. Both ends under the layout-cell ground truth T0 (434 links with a target page) and the model-defined tiers T1 (two-model agreement, 230 links) and T2 (GPT-5.5's boxes, 434); T3 and per-seed values in the supplement. P / R are seed means. $^\dagger$~no training, greedy decoding, one run; $^\ddagger$~closed API, one run.}
\label{tab:task1}
\end{table*}

Table~\ref{tab:task1} gives the cross-sheet results. GPT-6 Astra prompted zero-shot reaches 0.880 [0.82, 0.94] at the source end (P 0.80, R 0.98) and 0.933 [0.88, 0.99] with the sheet index, not separated from the hybrid pipeline ($+0.01$ [$-0.07$, 0.13]; $+0.07$ [$-0.02$, 0.21] with the index). GPT-5.5 reads some bubbles but places them poorly: it reaches 0.394 [0.30, 0.58] at the source end at precision 0.37, 0.439 with the pipeline's sheet index; the best open model reaches 0.247. The pipeline with its OCR reader reaches 0.720 [0.56, 0.85]; the fine-tuned 7B reader lifts it to 0.878 [0.74, 0.93] at precision 0.92--0.95 (F1 0.83--0.84 without the two largest projects), a paired margin of $+0.44$ [0.15, 0.57] over GPT-5.5 with the same index. Source-end precision against a text-layer index is partly tautological (a link that passes the resolver passes the ground-truth rule), so these numbers are reading recall under that index.

\begin{figure*}[t]
\centering
\begin{minipage}[b]{0.34\textwidth}\centering\includegraphics[width=\linewidth]{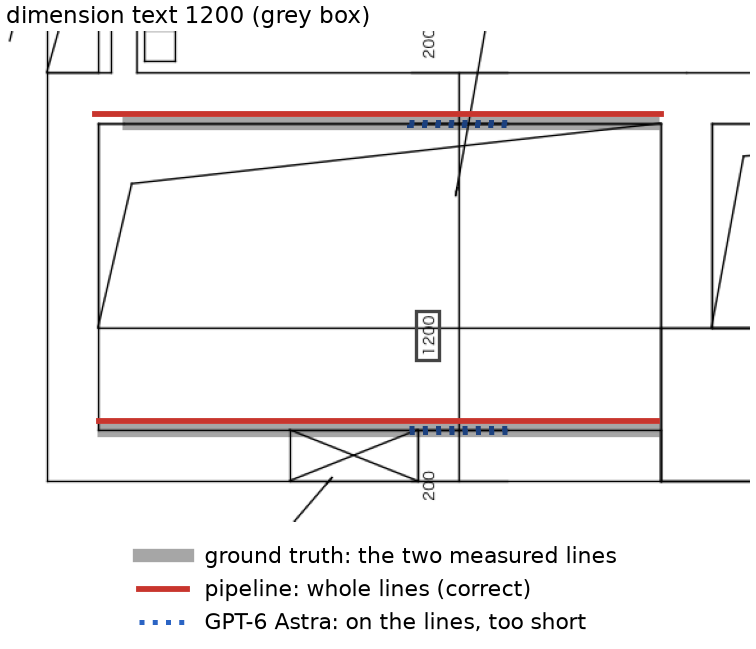}\\{\small (a) Task~2, dimension}\end{minipage}\hfill
\begin{minipage}[b]{0.63\textwidth}\centering\includegraphics[width=\linewidth]{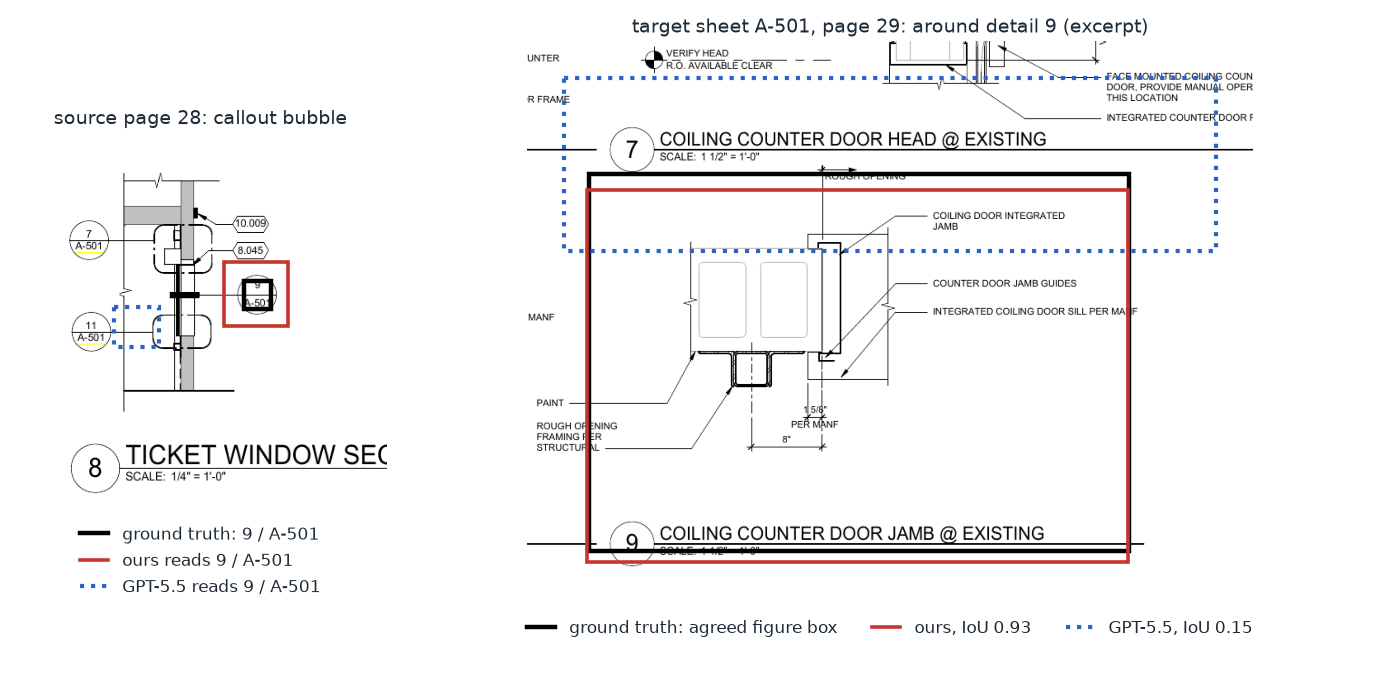}\\{\small (b) Task~1, callout}\end{minipage}
\caption{Qualitative examples. (a)~A covered dimension link on a drawing-disjoint block: the pipeline boxes both measured lines whole; GPT-6 Astra given the scale centres on both lines with boxes too short for the whole-element rule, which the centre rule accepts. (b)~Set x055, title blocks removed: the bubble on page~28 reads ``9 / A-501''; ours and GPT-5.5 both read it. On sheet A-501 (excerpt) ours (red) boxes the figure of detail~9 (IoU 0.93 with the agreed ground truth, black); GPT-5.5 (blue dotted) boxes a strip across the title of detail~7 and the top of detail~9 (IoU 0.15).}
\label{fig:qualitative}
\end{figure*}

At both ends the numbers depend on the definition of the target figure (Sec.~\ref{sec:results_tiers}). Under every tier each grounded-pipeline variant stays above the GPT-5.5 and 32B two-call chains (at most 0.35); Astra's two-call chain reaches 0.598 [0.40, 0.78] under T0, below the cell-trained localiser (0.685), and 0.870 [0.81, 0.96] under T1; under the agreement tier our grounding with a localiser trained on model-made figure boxes reaches 0.827 [0.69, 0.89] and GPT-5.5 drawing the region at inference 0.860 [0.74, 0.91], a paired difference of $+0.03$ [$-0.01$, 0.09]; Fig.~\ref{fig:qualitative}b shows an example.

\subsection{Task 2: dimensions and tags within one image}
\label{sec:results_task2}

\begin{table*}[t]
\centering\small
\setlength{\tabcolsep}{4pt}
\resizebox{\textwidth}{!}{\begin{tabular}{@{}lccccc@{}}
\toprule
System & dims 150 & dims 95 [95\,\% CI] & tags 150 & tags 95 [95\,\% CI] & text-only F1, 95 (dims / tags) \\
\midrule
Qwen2.5-VL-72B zero-shot$^{\dagger}$ & 0.005 & 0.008\,{\scriptsize [0.00, 0.03]} & 0.000 & 0.000\,{\scriptsize [0.00, 0.00]} & 0.04 / 0.00 \\
Qwen3-VL-32B zero-shot (4\,MP)$^{\dagger}$ & 0.000 & 0.000\,{\scriptsize [0.00, 0.00]} & 0.009 & 0.000\,{\scriptsize [0.00, 0.00]} & 0.00 / 0.06 \\
Qwen3-VL-235B-A22B zero-shot$^{\dagger}$ & 0.010 & 0.000\,{\scriptsize [0.00, 0.00]} & 0.043 & 0.041\,{\scriptsize [0.00, 0.09]} & 0.01 / 0.12 \\
GPT-5.5 zero-shot$^{\ddagger}$ & 0.101 & 0.065\,{\scriptsize [0.03, 0.11]} & 0.443 & 0.441\,{\scriptsize [0.33, 0.56]} & 0.80 / 0.70 \\
GPT-5.5 $+$ scale constant (dims only)$^{\ddagger}$ & 0.137 & 0.087\,{\scriptsize [0.03, 0.16]} & -- & -- & 0.82 / -- \\
GPT-6 Astra zero-shot$^{\ddagger}$ & 0.353 & 0.284\,{\scriptsize [0.19, 0.38]} & \textbf{0.794} & \textbf{0.788\,{\scriptsize [0.69, 0.86]}} & 1.00 / 0.83 \\
GPT-6 Astra $+$ scale constant (dims only)$^{\ddagger}$ & \textbf{0.384} & \textbf{0.348\,{\scriptsize [0.24, 0.46]}} & -- & -- & 0.99 / -- \\
Qwen2.5-VL-7B LoRA, both tiers & 0.014\,{\scriptsize$\pm$}0.005 & 0.005\,{\scriptsize$\pm$}0.004\,{\scriptsize [0.00, 0.01]} & 0.691\,{\scriptsize$\pm$}0.017 & 0.690\,{\scriptsize$\pm$}0.013\,{\scriptsize [0.63, 0.75]} & 0.16 / 0.76 \\
Qwen3-VL-32B LoRA & 0.056\,{\scriptsize$\pm$}0.014 & 0.057\,{\scriptsize$\pm$}0.020\,{\scriptsize [0.02, 0.10]} & 0.736\,{\scriptsize$\pm$}0.008 & 0.747\,{\scriptsize$\pm$}0.025\,{\scriptsize [0.69, 0.81]} & 0.43 / 0.80 \\
Pipeline, dimensions: raster geometry, whole walls, gap 32 & 0.331\,{\scriptsize$\pm$}0.010 & 0.340\,{\scriptsize$\pm$}0.007\,{\scriptsize [0.26, 0.43]} & -- & -- & 0.55 / -- \\
Pipeline, tags: Faster R-CNN $+$ Florence-2 text & -- & -- & 0.598\,{\scriptsize$\pm$}0.004 & 0.568\,{\scriptsize$\pm$}0.002\,{\scriptsize [0.48, 0.65]} & -- / 0.57 \\
\emph{Oracle input:} pipeline tags with rendered text & -- & -- & 0.714\,{\scriptsize$\pm$}0.008 & 0.681\,{\scriptsize$\pm$}0.005\,{\scriptsize [0.60, 0.75]} & -- / 0.69 \\
\emph{Oracle input:} SymPointV2 (vector) $+$ our linker$^{\dagger}$ & -- & -- & 0.722 & 0.701\,{\scriptsize [0.62, 0.77]} & -- / 0.71 \\
\emph{Oracle input:} geometric linker on true primitives with layer roles$^{\dagger}$ & 0.497 & 0.522\,{\scriptsize [0.40, 0.64]} & 0.752 & 0.710\,{\scriptsize [0.63, 0.78]} & -- \\
\emph{Oracle input:} same, without layer roles$^{\dagger}$ & 0.159 & 0.160\,{\scriptsize [0.08, 0.25]} & 0.752 & 0.710\,{\scriptsize [0.63, 0.78]} & -- \\
\bottomrule
\end{tabular}
}
\caption{Task~2 on the 150 CAD test blocks and the 95 drawing-disjoint blocks (primary), grounded F1, frozen scorer, covered-only; brackets are 95\,\% block-bootstrap intervals (150-block intervals and P / R in Table~\ref{tab:task2_ci150}, full-image scores in Table~\ref{tab:fullimage}, supplement). Text-only F1 ignores the target. ``--'': type not addressed. Oracle rows run the linker on true vector geometry; its nearest-primitive target choice predates the revised targets, so the dimension oracle is a reference, not a bound. $^\dagger$~no training, greedy decoding, one run; $^\ddagger$~closed API, one run. Omitted (0.000 in every column): Qwen2.5-VL-7B at 1.6 and 4\,MP, Qwen3-VL-4B at two budgets, Molmo2-8B and MechVL-4B; Qwen3-VL-30B-A3B scores at most 0.042 (supplement).}
\label{tab:task2}
\end{table*}

Table~\ref{tab:task2} gives the within-image results.

\textbf{Reading and grounding.} Open VLMs prompted zero-shot score at most 0.041 on either type on the disjoint blocks, whatever their size or resolution; the mechanical-drawing fine-tune of Qwen3-VL-4B scores zero, as does its base model. The text-only column separates reading from grounding. The open models already fail at reading (at most 0.12). GPT-5.5 reads dimension texts at 0.80 and tag codes at 0.70 but grounds them at 0.065 and 0.441, so under the whole-element rule its failure is localisation. GPT-6 Astra reads at 1.00 and 0.83 and closes the gap on tags, not on dimensions.

\textbf{Tags.} Astra grounds covered tags at 0.788 and the fine-tuned 32B at 0.747 [0.69, 0.81] (precision 0.89--0.95); the two are not separated ($+0.04$ [$-0.07$, 0.13]), and the tag labels are not audit-confirmed (Sec.~\ref{sec:derivation}). Both lead the raster pipeline (0.568 at precision 0.98--1.00, recall 0.40), by $+0.22$ [0.11, 0.33] and $+0.18$ [0.08, 0.29]. Astra's full-image tag precision (0.28 on the 150 blocks) is a lower bound, since the uncovered tag texts on these blocks have no ground truth (supplement).

\textbf{Dimensions.} Astra grounds dimensions at 0.284. Fine-tuning on the earlier targets does not help under the whole-element rule (0.005 and 0.057; the 32B reaches 0.149 under the centre rule), although the 32B's text-only F1 on dimensions is 0.43. Retrained on the revised targets (supplement), the geometric pipeline reaches 0.340 [0.26, 0.43] at precision 0.53--0.66: $+0.253$ [0.168, 0.345] over GPT-5.5 given the scale, and not separable from Astra ($-0.01$ [$-0.13$, 0.11] given the scale; $+0.06$ [$-0.06$, 0.18] without). The lead over GPT-5.5 rests on boxing the whole element (Fig.~\ref{fig:qualitative}a). Under the post-hoc centre rule (Table~\ref{tab:rm17}, supplement) GPT-5.5 given the scale scores 0.352 against the pipeline's 0.392 ($+0.04$ [$-0.05$, 0.14]), and Astra given the scale 0.626, ahead of the pipeline by 0.236 [0.151, 0.322]. On all 150 blocks the pipeline scores 0.331 and Astra given the scale 0.384 ($-0.05$ [$-0.14$, 0.05]).

\textbf{Disjoint blocks.} The 95 disjoint blocks score 0.05--0.08 below the 55 same-drawing blocks for every trained tag detector and the CAD-only 7B, while the fine-tuned 32B, the both-tier 7B and GPT-5.5 are flat on tags and the dimension pipeline is not lower (Table~\ref{tab:leak}, supplement). A detector retrained without the overlapping drawings scores the same 0.598, so the gap looks like block difficulty. The 95 were made primary on 20 October, before the Astra runs and the label revisions.

\subsection{What counts as the target figure}
\label{sec:results_tiers}

\begin{figure}[t]
\centering
\includegraphics[width=\columnwidth]{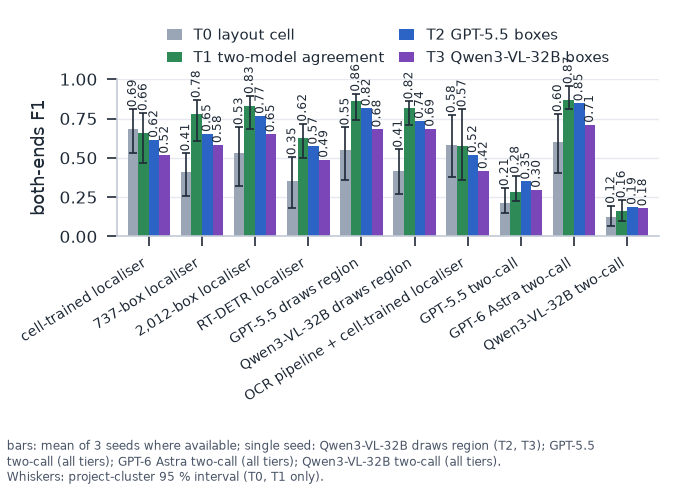}
\caption{Both-ends F1 on Task~1 under four ground-truth definitions of the target figure: the layout cell (T0), the boxes two models agreed on (T1), and each model's own figure boxes (T2, T3); bars are seed means or single runs, whiskers (T0 and T1) the project-cluster 95\,\% interval.}
\label{fig:tiers}
\end{figure}

Figure~\ref{fig:tiers} and Table~\ref{tab:task1} report every both-ends system under the tiers of Sec.~\ref{sec:tiers}. Against the GPT-5.5 and 32B two-call chains the order is the same under every tier: the lowest grounded-pipeline variant is above the higher of them (0.353 against 0.210 under T0, 0.575 against 0.280 under T1); Astra's chain is not (0.598 under T0, 0.870 under T1). Within the pipeline family the order follows the training definition: the cell-trained localiser leads under T0 (0.685 against 0.528 for the figure-trained one) and under T1 trails the figure-trained and region-drawing variants (0.658 against 0.780--0.860); the 32B region drawer swings by 0.405 and the 737-box localiser by 0.370. GPT-5.5 is needed once, to label training pages, not per query: a Faster R-CNN trained on 2{,}012 model-made boxes is within 0.033 of it under T1 and 0.048 under T2 (every T1 box involves GPT-5.5, which favours the GPT-5.5-draws arm).

\subsection{Ablations of the pipeline}
\label{sec:results_ablation}

Of eight registered dimension-matcher variants, decided on the test blocks, one was adopted; the component ablations and the check on development blocks are in the supplement.

\section{Discussion}
\label{sec:discussion}

\paragraph{Prompted and fine-tuned VLMs under this protocol.}
Fine-tuned models learn tags (7B 0.690) but stay at or below 0.057 on dimensions under the whole-element rule and 0.007 on callouts although their text-only F1 on dimensions reaches 0.43 and their ungrounded callout recall 0.31. This recipe (one schema, two epochs, no tuning) was trained on the earlier dimension targets, which differ from the scored ones for 190 of the 404 test links, so whether fine-tuning can learn line-pair targets is open; for cross-page targets it did not.

\paragraph{Frontier or on-premise.}
We measure the frontier rather than try to beat it: drawings of facilities can be confidential, and where a contract or regulation forbids third-party processing, a cloud API, even an enterprise one, is not an option. Open-weight systems are then the alternative: they beat GPT-5.5 on callout sources, covered tags and, under the whole-element rule, dimensions, and are not separated from Astra (tags unconfirmed; Astra leads on dimensions under the centre rule, and ran once, unpinned), at the cost of fine-tuning on derived links or building a pipeline per type; prompted zero-shot they are not usable. The callout pipeline needs the PDF's text layer; localisers trained on GPT-5.5 boxes, and the variant that calls GPT-5.5 for the region, are not fully local.

\paragraph{The dimension ceiling is candidate recall.}
Seven dimension-linker variants were killed and one adopted: with LSD the correct pair is a candidate for 128 of 375 covered texts. The stage that loses the most is telling dimension lines from walls on a raster, and an off-the-shelf learned detector not trained on drawings~\cite{hawp} instead of LSD scores 0.117.

\paragraph{How much of a lead is agreement with the rule?}
For callouts only the source end has a definition in the file and an objective test; the figure of a detail does not. Each winner also shares machinery with its type's derivation (extension-line geometry; the text-layer index), so part of its lead could be agreement with the rule. Three observations bound this. For callout sources, Astra without the sheet index shares none of the machinery and is not separated from the pipeline, though it may have seen the drawings. For covered tags, the 3\,\% wrong-neighbour rate of the tag test would bound the effect, but the single-annotator audit (0.195) disputes that rate. For dimensions the pipeline has no margin over Astra, and its margin over GPT-5.5 is the element extent the rule itself defines. The headroom is dimensions and the target figure.

\paragraph{What is usable today.}
The callout pipeline returns resolving bubbles at precision 0.92--0.95, partly by construction: it drops most non-resolving bubbles, so it cannot flag broken ones. Astra returns them at precision 0.80, or 0.89 with the sheet index (supplement). Covered tags reach precision near 0.9 (full-image lower bounds, 150 blocks: Astra 0.28, 32B 0.46). No tested system is usable for dimensions: the pipeline links 2--4\,\% of a plan's dimension texts correctly, a lower bound.

\paragraph{Limitations.}
The audit is partial (one annotator for most types, a fast dimension pass, no recall pass). The tests admit a wrong neighbour for 3\,\% of tags, a wrong span for at least 2\,\% of dimensions (3\,\% of those scored) and a misread sheet identifier for most callouts. CAD scores are covered-only: 19\,\% of dimension and 49\,\% of tag texts on the test blocks have a passing link (14\,\% and 41\,\% split-wide); uncovered texts are characterised only by an AI-classified sample (supplement). Each closed model ran once, and Astra may have seen the public drawings and FloorPlanCAD's labels (not run on the synthetic tier). Imperial dimensions and US door tags need scale notes and schedule lookups, scans an OCR index.

\section{Conclusion}
\label{sec:conclusion}
Link ground truth can be derived from source files and filtered by objective tests, audit-supported for three of six link kinds. Zero-shot open VLMs (our protocol) do not ground these links; on-premise systems beat GPT-5.5 on callout sources and covered tags (labels unconfirmed; on dimensions only when the whole element is boxed) and are not separated from GPT-6 Astra on callout sources; dimensions and the target figure stay open.

\section*{LLM Usage Statement}
\label{sec:llm}
Besides the vision--language models we evaluate (Sec.~\ref{sec:systems}) and the two models that box the target figure in one ground-truth tier (Sec.~\ref{sec:tiers}), we used an AI assistant (Claude, Anthropic, through Claude Code) as follows. For the code, it wrote the implementation, integrated the open-source models into our pipelines, and produced the figures and tables from the outputs. For the writing, it compiled an in-depth list of related work and checked the authors' text for grammar and coherence. It also classified, in one visual pass not checked by the authors, the sample of uncovered texts reported in the supplement.

{
    \small
    \bibliographystyle{ieeenat_fullname}
    \bibliography{main}
}

\clearpage
\setcounter{page}{1}
\maketitlesupplementary
\appendix

\section{Related benchmarks}
\begin{table*}[h]
\centering\small
\setlength{\tabcolsep}{4pt}
\resizebox{\textwidth}{!}{%
\begin{tabular}{llllccl}
\toprule
Benchmark / dataset & Venue & Unit & What is labelled & Links & Cross-sheet & Both ends boxed \\
\midrule
FloorPlanCAD~\cite{floorplancad} & ICCV 2021 & CAD block & primitive semantics, instances & no & no & -- \\
ArchCAD-400K~\cite{archcad} & NeurIPS 2025 & CAD chunk & 27 element classes & no & no & -- \\
ResPlan~\cite{resplan} & arXiv 2025 & vector plan & rooms, doors, adjacency graph & adjacency & no & -- \\
ParaCAD~\cite{paracad} & arXiv 2025 & mechanical sketch & dimension $\to$ primitive & yes & no & vector only \\
SketchGraphs~\cite{sketchgraphs} & ICML-W 2020 & CAD sketch & constraints with entity references & yes & no & vector only \\
MechVQA~\cite{mechvqa} & ICML 2026 & mechanical image & 10 QA tasks incl.\ annotation $\to$ feature & by name & no & no \\
AECV-Bench~\cite{aecvbench} & arXiv 2026 & floor-plan image & OCR, counting, spatial QA & no & no & no \\
AEC-Bench~\cite{aecbench} & arXiv 2026 & multi-sheet set & agent tasks incl.\ cross-reference resolution & pass/fail & yes & no \\
Enginuity~\cite{enginuity} & arXiv 2026 & diagram $+$ table & callout $\to$ parts-table row & yes & no & no \\
OmniDocBench~\cite{omnidocbench} & CVPR 2025 & document page & layout, text, reading order & order & no & boxes \\
FUNSD / XFUND~\cite{funsd,xfund} & ICDAR-W 2019 / Findings ACL 2022 & form page & semantic entities, entity linking & yes (XFUND: F1) & no & boxes \\
\midrule
\textbf{Ours} & -- & CAD block, PDF sheet set, synthetic plan & 5 link types, typed per link & \textbf{yes} & \textbf{yes} & \textbf{yes} \\
\bottomrule
\end{tabular}}
\caption{Benchmarks and datasets nearest to ours. Three rows (MechVQA, AECV-Bench, AEC-Bench) are verified claim by claim against the papers; the ParaCAD, SketchGraphs, Enginuity, OmniDocBench and FUNSD / XFUND rows were checked against their abstract pages (FUNSD and XFUND against the papers' task definitions). Outside drawings, FUNSD and XFUND link boxed entities and XFUND scores the links with F1; among drawing resources none scores grounded link recovery per type across the sheets of a set with boxes at both ends.}
\label{tab:related}
\end{table*}

Typed relations between boxed entities are scored in natural images, by visual relationship detection~\cite{vrd} and Visual Genome~\cite{visualgenome}, and annotated between diagram constituents in AI2D~\cite{ai2d}; none covers technical drawings or references across pages.

\section{Benchmark construction}
\begin{figure*}[h]
\centering
\includegraphics[width=\textwidth]{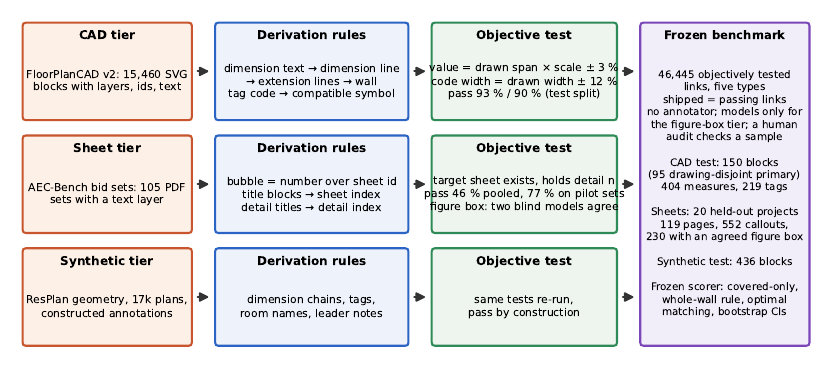}
\caption{Benchmark construction. CAD and sheet links are derived from the vector geometry or the PDF text layer by rules and kept only if they pass an objective test separate from the rule; synthetic links are known by construction; no annotator produces ground truth, and models only for the target-figure boxes of Sec.~\ref{sec:tiers}. The right box lists the frozen test sets and the frozen scorer.}
\label{fig:construction}
\end{figure*}

Figure~\ref{fig:construction} shows how the three tiers are built.

\section{Systems overview}
\begin{figure*}[h]
\centering
\includegraphics[width=\textwidth]{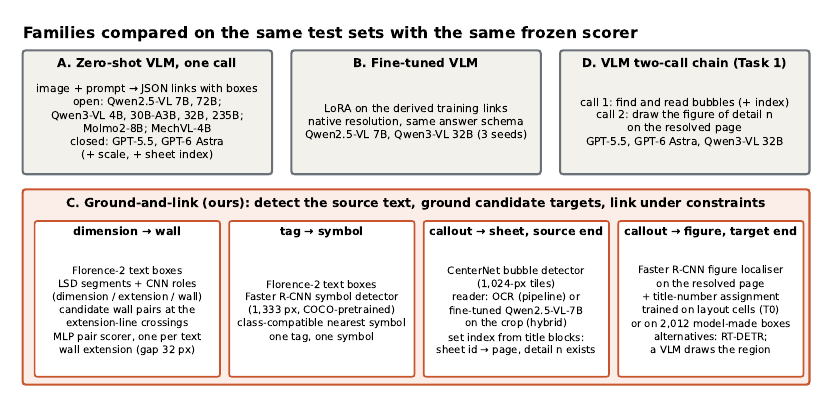}
\caption{The families compared. A: one call, image and prompt in, JSON links with boxes out. B: the same open models with LoRA adapters trained on the derived training links. C: the ground-and-link pipeline, one branch per link type; the hybrid replaces the reader of the callout branch by a fine-tuned 7B VLM reading the bubble crop. D: a two-call VLM chain that mirrors the pipeline's structure for Task~1.}
\label{fig:systems}
\end{figure*}

Figure~\ref{fig:systems} shows the system families of Sec.~\ref{sec:systems}.

\section{Resolution seen by each arm}
CAD blocks are rendered at 2{,}000\,px and sheets at 3{,}600\,px on the long side. The open-VLM runner's default pixel budget is $2048 \times 28^2 = 1{,}605{,}632$ pixels, so a 2{,}000-px block is seen at about 1{,}267\,px square; arms marked 4\,MP use a budget of 4{,}000{,}000 pixels, which still downsamples a 3{,}600-px sheet. The 235B runs through vLLM under the default budget. The API arms send the full PNG. Fine-tuned arms train and infer at the 4\,MP budget and answer in original-image pixels, so the runner's rescaling is undone before scoring; the bubble reader runs on 448-px crops at a $512 \times 28^2$ budget. Table~\ref{tab:coords} gives, per zero-shot family, the convention received and the rescaling applied; the smoke test asked the tags prompt on two pilot blocks, printed the largest coordinate against the image size and overlaid the boxes under the relative-1000 reading when the largest coordinate was at most 1{,}000 on an image wider than that. One stored run (the 32B drawing regions) had the Qwen2.5 factor applied to 0--1000 boxes; it was undone from the stored factor and page sizes before scoring and the runner was fixed.
\begin{table}[h]
\centering\small
\setlength{\tabcolsep}{3pt}
\resizebox{\columnwidth}{!}{%
\begin{tabular}{@{}llll@{}}
\toprule
Family (arms) & input seen & convention received & rescaling \\
\midrule
Qwen2.5-VL 7B, 72B & 1.6\,MP (7B also 4\,MP) & absolute px of the resized input & $\times\,W / (\text{grid}_w \cdot 14)$ from the processor \\
Qwen3-VL 4B, 30B-A3B, 32B & 1.6\,MP (4B, 32B also 4\,MP) & 0--1000 relative & $\times\,W/1000$, $H/1000$ \\
Qwen3-VL 235B-A22B (vLLM) & 1.6\,MP & 0--1000 relative & $\times\,W/1000$, $H/1000$ \\
Molmo2-8B & processor default & 0--1000 relative & $\times\,W/1000$, $H/1000$ \\
MechVL-4B (Qwen3-VL base) & 1.6\,MP & 0--1000 relative & $\times\,W/1000$, $H/1000$ \\
GPT-5.5 (API) & full PNG sent; no rescaling found (probe below) & absolute px of the sent image & none (factor 1.0) \\
GPT-6 Astra (API, OpenRouter) & full PNG sent; not probed & absolute px of the sent image & none (factor 1.0) \\
\bottomrule
\end{tabular}}
\caption{Coordinate handling per zero-shot family, from the runner code.}
\label{tab:coords}
\end{table}

\textbf{GPT-5.5 coordinate probe.} GPT-5.5 was asked, with the request settings of the benchmark runs, to box named texts whose ground-truth boxes are known: four dimension texts with a value unique in the block on 20 test blocks (2{,}000\,px) and four callout symbols on 20 test sheet pages (3{,}600\,px on the long side); 39 of 40 calls answered. On blocks the median centre error is 3\,px and 88\,\% of the 58 boxes centre within 50\,px of the target; on sheets 25\,px and 65\,\% of 65. A line fitted to the predicted against the true centres of those hits has slope 0.999 and 1.001 on blocks and 0.993 and 0.998 on sheets (x, y), so the model answers in the pixels of the image it was sent and no rescaling is applied (median IoU 0.64 on blocks; probe run on 2026-11-03 with the model identifier and settings of the benchmark calls of 2026-09-28); its 171 stored dimension-text boxes on the test blocks agree (slopes 1.006 and 1.004, median centre error 4\,px). On sheets its misses are other objects and loose boxes (no box reaches IoU 0.5), not a shifted frame.

\section{System and sampling details}
\label{sec:sysdetails}
\textbf{Sampling.} The 150 CAD test blocks (404 \type{measures}, 219 \type{tags}) are the first 150 blocks with a passing link in a seed-2029 shuffle of the FloorPlanCAD test split after excluding, at block level, the 18 pilot, 100 role-classifier and 80 earlier confirmation blocks; the 2{,}000 training blocks are the first 2{,}000 train-split blocks with passing links in filename order; the 436 synthetic test blocks tile the first 100 ResPlan test plans under seed 0.

\textbf{Zero-shot models.} Open models: Qwen2.5-VL 7B and 72B~\cite{qwen25vl}, Qwen3-VL 4B, 30B-A3B, 32B and 235B-A22B~\cite{qwen3vl}, Molmo2-8B~\cite{molmo2}, and MechVL-4B~\cite{mechvqa}, a Qwen3-VL-4B fine-tuned on mechanical-drawing questions (its base model is the control). Closed models: GPT-5.5 (\texttt{openai/gpt-5.5}, cloud.ru endpoint, September--October 2026) and GPT-6 Astra (OpenRouter alias \texttt{openai/gpt-6-astra}, not a pinned snapshot, accessed 2026-11-04 with the same request body, the low reasoning setting unconfirmed by the provider), temperature~0, once each; the Astra arms were added after the other systems' runs and were not pre-registered. Coordinates are converted per model family as documented and checked by a smoke test on two pilot blocks (supplement table); the API models' are left as returned, which the probe above confirms for GPT-5.5 (Astra was not probed). The coordinate probe of GPT-5.5 gives a fitted scale of 0.99--1.00 and a median centre error of 3\,px on blocks and 25\,px on sheets.

\textbf{Fine-tuning recipe.} LoRA adapters of rank 16, alpha 32, dropout 0.05 on all attention and MLP projections; AdamW, learning rate $10^{-4}$, one-cycle schedule, two epochs, fixed a priori.

\section{Prompts}
\label{sup:prompts}
The zero-shot prompts, one per type, are frozen and identical for every model; placeholders \{W\}, \{H\} take the image size and \{N\} the detail number. The \type{measures} prompt reads: \emph{``This image is a floor-plan fragment from a CAD drawing, \{W\} pixels wide and \{H\} pixels high. Dimension annotations show a number (in millimetres, e.g.\ 1500) next to a dimension line whose extension lines run to the two elements being measured (walls, columns, openings, grid axes). For EVERY dimension number, return the bounding box of the number text and the bounding boxes of the TWO elements (line segments) whose distance it measures. Return ONLY JSON: \{``dimensions'': [\{``value'': ``1500'', ``text\_bbox'': [x0, y0, x1, y1], ``element\_bboxes'': [[x0, y0, x1, y1], [x0, y0, x1, y1]]\}, \ldots]\} in pixel coordinates (origin top-left).''} The \type{tags} and callout prompts follow the same pattern. The scale variant appends \emph{``Scale: in this image 1 drawing unit = 100 mm = 20 px, so a dimension value of V mm spans V/5 px between its two extension lines.''} The index variant inserts \emph{``The drawing set contains these sheet numbers: \ldots. Detail numbers that exist on each sheet: \ldots. A callout is valid only if its sheet number is in this list and its detail number exists on that sheet.''} The second call of the two-call chain names the detail number and asks for the box enclosing the whole drawing of that detail with its title; the figure-segmentation call asks for every drawing on the sheet with its title number. The 7B was also run with a prompt carrying a worked example and the coordinate convention. All prompts ship with the code.

\section{Scorer}
\label{sup:scorer}
A paired difference is the mean over the paired resamples of the difference between the two systems, not the difference of the point estimates; with project-cluster resampling the two can differ (callouts: Astra with the index minus the hybrid pipeline $+0.069$, while $0.933 - 0.878 = 0.055$). Zero-shot open models are decoded greedily and run once: a rerun of Qwen2.5-VL-7B and Qwen3-VL-32B on 20 CAD blocks (two subtasks each) and 5 sheet pages reproduced all 45 stored outputs of each model byte for byte.

Grounded F1 per type. Source match: the text string, upper-cased, must equal the ground truth and the boxes overlap at IoU $\geq 0.5$; for callouts the predicted bubble box centre must lie within 1.2 heights of the bubble text and its longer side be at most 4 text heights (the scorer file has SHA-256 prefix a4d87cf37499, version of 2026-10-23). Target match: symbol, room and figure boxes at IoU $\geq 0.5$; dimension target lines (walls, grid axes and other elements; shares below) under the axis criterion, which reads every predicted target box, thin LSD box or thick VLM box alike, as a line along its longer side: the box must have the ground-truth segment's orientation (a box shorter than 24\,px is exempt from the orientation test), its thickness must be at most 80\,px, its centre line must lie within 6\,px of the ground-truth line or the ground-truth line must lie inside the box, the overlap along the axis must reach 50\,\% of the ground-truth length, and the predicted length may be at most twice the ground-truth length plus 24\,px; a predicted line also matches when it hits the maximal collinear drawn line that contains the ground-truth primitive (a wall drawn as several segments); both targets of a dimension in either order; sheets by page identity and detail number. The legal targets are the labelled primitives the extension lines touch (walls, columns, openings, grid axes); the scorer does not restrict the class; their shares are given below. The parameters were set when the criterion was introduced and not tuned on test scores. One-to-one assignment by maximum bipartite matching (replacing greedy first-match changed no number by more than 0.001). Covered-only applies to the CAD-block types; sheet arms are scored in full. Both-ends is its own assignment; a source-matched prediction whose ground-truth link has no region is neither a true nor a false positive at the target end. Full-image scores for the main arms are in Table~\ref{tab:fullimage}. Bootstraps use 1{,}000 resamples (seed 0) over blocks or projects, one index matrix per item set so that all intervals and the paired differences share resamples; intervals are those of the seed-mean F1. The frozen scorer is the one whose hash is recorded with the frozen table; the hashed version already contains an opt-in containment criterion that is off by default.

\section{Derivation rules and tolerances}
\label{sup:rules}
CAD tier: dimension layers are identified by name; the dimension line is the dimension-layer segment parallel to the text's rotation within 5$^\circ$ whose midpoint is within 2.5 text heights of the text anchor; extension lines are perpendicular dimension-layer segments starting within 0.3 units of its endpoints; the target is searched within 3 units of the extension line's far end and 0.5 units of its continuation. On the scored test blocks and the pipeline's training blocks (the \emph{revised targets}) it is the nearest labelled primitive or grid line that lies on the extension line's axis (both ends within 0.05 units of the axis, at most 3 units ahead; at equal distance a labelled primitive is kept over a grid line); where no line lies on the axis it is the nearest labelled primitive, and of several equally near (a corner) the one that continues the extension line. In the bulk manifest and the VLM fine-tuning data (the \emph{earlier targets}) it is the nearest labelled primitive, the first in file order at a corner. The revision followed an annotator's question during the audit and used the geometry and renderings of the labels, no system output; it was made in two steps (the corner choice, then the axis rule), and at the second every image-input system with a non-zero score stayed or moved up, the closed models included, which never saw the labels (95 blocks: GPT-5.5 given the scale 0.082 to 0.087, Astra given the scale 0.290 to 0.348, the pipeline without retraining 0.280 to 0.324). The revised targets differ from the earlier rule on 190 of the 404 links; 734 of their 808 target ends lie on a line that continues the extension line, and 74 have no such line within the search distance; the 134 further links the revised rule would derive on the 150 blocks are not added; a link is emitted only if both targets are found and neither reaches the block boundary. Scale 100\,mm per unit (19 of 19 files checked); tolerance 3\,\% on value $=$ span $\times$ scale. Tags: a code matching \texttt{[A-Z]\{1,3\}\textbackslash d\{3,4\}} or four digits links to the nearest class-compatible door or window instance within 3 units, ties produce no link; the first digits encode the width in decimetres; tolerance 12\,\%. Sheet tier: a bubble is a one- or two-digit word stacked over a sheet-identifier word inside one circle path; the detail index holds the large-font integers (font height at least twice the body text) on each page; a link resolves if the identifier is in the title-block index and the number is in the target page's detail index. Pass and fail counts per split are in the manifest statistics.

The CAD rules find dimension layers by their names in FloorPlanCAD's files; drawings from other offices with other layer names need new name lists. The two revisions of the dimension targets were made with the scores on the earlier targets known. The scores before and after the second step are given above.

\section{Split rules as realised}
Sheet split v1.3: the three rule-development sets and the three pilot sets stay in training; sibling sets of one client are kept in one split; every other set with at least four derived callouts goes to test; validation holds seven mid-sized sets. Train 11 projects / 940 links / 121 pages, validation 7 / 198 / 54, test 20 / 552 / 119; the four largest test projects hold 121, 91, 72 and 70 links. The earlier v1.1 split (11 test projects, 56 pages, 263 links) is the development split; its numbers appear in the ablation table where marked.

\section{Full both-ends results by tier}
\begin{table}[h]
\centering\small
\setlength{\tabcolsep}{3pt}
\resizebox{\columnwidth}{!}{\begin{tabular}{@{}lcccc@{}}
\toprule
System & T0 & T1 & T2 & T3 (per seed) \\
\midrule
hybrid $+$ cell-trained localiser & 0.685\,{\scriptsize$\pm$}0.056 & 0.631 / 0.703 / 0.640 & 0.596 / 0.650 / 0.601 & 0.494 / 0.561 / 0.490 \\
hybrid $+$ 737-box localiser & 0.422 / 0.409 / 0.398 & 0.797 / 0.805 / 0.738 & 0.671 / 0.663 / 0.625 & 0.599 / 0.595 / 0.552 \\
hybrid $+$ 2{,}012-box localiser & 0.545 / 0.524 / 0.515 & 0.781 / 0.862 / 0.838 & 0.756 / 0.797 / 0.750 & 0.619 / 0.687 / 0.647 \\
hybrid $+$ RT-DETR & 0.399 / 0.365 / 0.295 & 0.661 / 0.711 / 0.497 & 0.610 / 0.643 / 0.465 & 0.538 / 0.533 / 0.395 \\
hybrid $+$ GPT-5.5 region & 0.549\,{\scriptsize$\pm$}0.004 & 0.847 / 0.866 / 0.868 & 0.811 / 0.819 / 0.819 & 0.679 / 0.690 / 0.675 \\
hybrid $+$ Qwen3-VL-32B region & 0.414\,{\scriptsize$\pm$}0.005 & 0.809 / 0.823 / 0.825 & 0.736 & 0.686 \\
GPT-5.5 two-call$^{\ddagger}$ & 0.210 & 0.280 & 0.350 & 0.298 \\
Qwen3-VL-32B two-call$^{\dagger}$ & 0.124 & 0.161 & 0.189 & 0.180 \\
OCR pipeline $+$ cell-trained localiser & 0.548 / 0.614 / 0.586 & 0.578 / 0.613 / 0.533 & 0.531 / 0.546 / 0.481 & 0.426 / 0.444 / 0.381 \\
GPT-6 Astra two-call ($+$ sheet index)$^{\ddagger}$ & 0.598 & 0.870 & 0.848 & 0.711 \\
GPT-6 Astra two-call (no index)$^{\ddagger}$ & 0.562 & 0.782 & 0.798 & 0.668 \\
\bottomrule
\end{tabular}
}
\caption{Both-ends F1 per seed under every tier (T0 layout cell, T1 agreement, T2 GPT-5.5 boxes, T3 Qwen3-VL-32B boxes), from the score logs; single values are one seed.}
\label{tab:bothends_full}
\end{table}
\begin{table}[h]
\centering\small
\setlength{\tabcolsep}{3pt}
\resizebox{\columnwidth}{!}{\begin{tabular}{@{}lccccc@{}}
\toprule
System & T0, 434 links & T0, 230 links & T1, 230 links & subset (434 $\to$ 230) & definition (T0 $\to$ T1) \\
\midrule
Hybrid + learned localiser (augmented, T0 cells), both ends & 0.685 & 0.663 & 0.658 & -0.022 & -0.005 \\
Pipeline, OCR reader + learned localiser, both ends & 0.583 & 0.613 & 0.575 & +0.030 & -0.038 \\
GPT-5.5 two-call (index; draws the region)$^{\ddagger}$ & 0.210 & 0.154 & 0.280 & -0.056 & +0.126 \\
Qwen3-VL-32B two-call, zero-shot$^{\dagger}$ & 0.124 & 0.112 & 0.161 & -0.012 & +0.049 \\
Hybrid grounding + GPT-5.5 draws the region & 0.549 & 0.499 & 0.860 & -0.050 & +0.361 \\
Hybrid grounding + Qwen3-VL-32B draws the region & 0.414 & 0.404 & 0.819 & -0.010 & +0.415 \\
Hybrid + localiser trained on 737 agreement boxes & 0.410 & 0.426 & 0.780 & +0.016 & +0.354 \\
Hybrid + localiser trained on 2,012 model-made boxes & 0.528 & 0.473 & 0.827 & -0.055 & +0.354 \\
Hybrid + RT-DETR localiser (737 boxes) & 0.353 & 0.359 & 0.623 & +0.006 & +0.264 \\
\bottomrule
\end{tabular}
}
\caption{Subset against definition: both-ends F1 under T0 on all 434 links, under T0 restricted to the 230 links that have an agreed box, and under T1 on the same 230 links (seed means).}
\label{tab:t0subset}
\end{table}
Table~\ref{tab:bothends_full} gives every seed under every tier and Table~\ref{tab:t0subset} separates the subset effect from the definition effect. Under the containment criterion (90\,\% of the predicted box inside the region) the hybrid with GPT-5.5 regions scores 0.562 under T1 and the GPT-5.5 chain 0.163.

\section{Synthetic tier: labels and notes}
\label{sec:results_synth}

\begin{table}[h]
\centering\small
\setlength{\tabcolsep}{3.5pt}
\resizebox{\columnwidth}{!}{\begin{tabular}{@{}lccc@{}}
\toprule
System & labels & annotates & tags \\
\midrule
Geometric baseline (nearest room / element)$^{\dagger}$ & 0.691 & 0.044 & -- \\
GPT-5.5 zero-shot$^{\ddagger}$ & 0.825 & 0.370 & 0.808 \\
Qwen2.5-VL-7B LoRA, CAD tier only & 0.347\,{\scriptsize$\pm$}0.036 & 0.004\,{\scriptsize$\pm$}0.007 & 0.488\,{\scriptsize$\pm$}0.007 \\
Qwen2.5-VL-7B LoRA, synthetic tier & \textbf{0.880\,{\scriptsize$\pm$}0.008} & \textbf{0.873\,{\scriptsize$\pm$}0.009} & \textbf{0.935\,{\scriptsize$\pm$}0.002} \\
Pipeline, symbol detector trained on the synthetic tier & -- & -- & 0.758\,{\scriptsize$\pm$}0.016 \\
Vector oracle with layer roles$^{\dagger}$ & -- & -- & 0.957 \\
\bottomrule
\end{tabular}
}
\caption{Synthetic tier, 436 test blocks, grounded F1; links constructed, not derived. The CAD-trained model was never shown a room label.}
\label{tab:synth}
\end{table}

Table~\ref{tab:synth} fills the two types only the synthetic tier supports: a 7B fine-tuned on the tier solves them (0.880, 0.873), GPT-5.5 solves labels zero-shot (0.825) but not leader notes (0.370). The CAD-trained 7B, never shown a room label, reaches 0.347 on room name $\to$ room: the answer schema transfers to an unseen relation. GPT-5.5 scores 0.808 on synthetic tags against 0.443 on real CAD tags, so this tier is no proxy for real drawings.

\section{Pipeline ablations}
Table~\ref{tab:ablation} isolates the components. For dimensions one of eight registered variants, chaining wall segments across openings, was adopted; the eight were decided on the test blocks, and on the 56 development blocks the adoption and four of the seven kills reproduce, two do not and the 7B judge was not rerun (Sec.~\ref{sec:matcherdev}). The structural constraint acts on precision, as the ground truth's own one-text-one-link rule makes likely: without it tags fall from 0.598 to 0.562 (precision 0.98 to 0.64) and dimensions from 0.237 to 0.172 (0.42 to 0.16; variant trained before the revision).

\begin{table*}[h]
\centering\small
\setlength{\tabcolsep}{5pt}
\resizebox{\textwidth}{!}{\begin{tabular}{@{}llcc@{}}
\toprule
Type & Component changed & From & To \\
\midrule
tags & detector CenterNet v5 $\to$ Faster R-CNN (Florence text) & 0.319\,{\scriptsize$\pm$}0.026 & 0.598\,{\scriptsize$\pm$}0.004 \\
tags & text stage Florence-2 $\to$ rendered text & 0.598\,{\scriptsize$\pm$}0.004 & 0.714\,{\scriptsize$\pm$}0.008 \\
tags & one-text-one-link constraint removed (P 0.98 $\to$ 0.64) & 0.598\,{\scriptsize$\pm$}0.004 & 0.562\,{\scriptsize$\pm$}0.005 \\
dims & constraint removed (P 0.42 $\to$ 0.16) & 0.237\,{\scriptsize$\pm$}0.013 & 0.172\,{\scriptsize$\pm$}0.014 \\
dims & wall extension gap 8 $\to$ 32 (threshold on 56 blocks) & 0.274\,{\scriptsize$\pm$}0.009 & 0.331\,{\scriptsize$\pm$}0.010 \\
dims & scorer: fragment credit (seg\_hit) $\to$ whole-wall rule (axis), SVG-assisted arm & 0.303\,{\scriptsize$\pm$}0.012 & 0.134\,{\scriptsize$\pm$}0.013 \\
callouts & reader OCR $\to$ fine-tuned 7B (v1.3) & 0.720\,{\scriptsize$\pm$}0.018 & 0.878\,{\scriptsize$\pm$}0.006 \\
both ends & localiser trained on cells $\to$ 2{,}012 model-made boxes (T1) & 0.658\,{\scriptsize$\pm$}0.039 & 0.827\,{\scriptsize$\pm$}0.042 \\
both ends & localiser Faster R-CNN $\to$ RT-DETR, 737 boxes (T1) & 0.780\,{\scriptsize$\pm$}0.037 & 0.623\,{\scriptsize$\pm$}0.112 \\
GPT-5.5$^{\ddagger}$ & sheet index given (v1.3) & 0.394 & 0.439 \\
\bottomrule
\end{tabular}
}
\caption{Pipeline ablations, grounded F1 on the frozen test sets (150 CAD blocks; sheet split as marked). The constraint rows measure the one-text-one-link rule that the ground truth itself was built with. Removing credit for wall fragments (the frozen axis rule) more than halves the earlier SVG-assisted dimension number, from 0.303 to 0.134. All dimension rows are scored on the revised targets; the constraint rows and the SVG-assisted arm were trained before the revision.}
\label{tab:ablation}
\end{table*}

\begin{figure}[h]
\centering
\includegraphics[width=\linewidth]{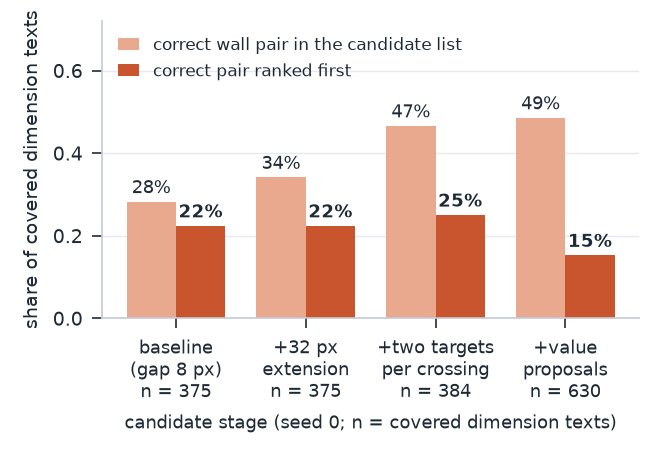}
\caption{Where dimension recall dies with the LSD candidate generator (seed-0 candidate dumps; revised targets, lists and ranking from scorers trained before the revision). Light: share of texts whose correct target pair is anywhere in the candidate list; dark: share whose top-ranked pair is correct. Richer lists raise the ceiling and not the score.}
\label{fig:ceiling}
\end{figure}

\begin{figure}[h]
\centering
\includegraphics[width=\linewidth]{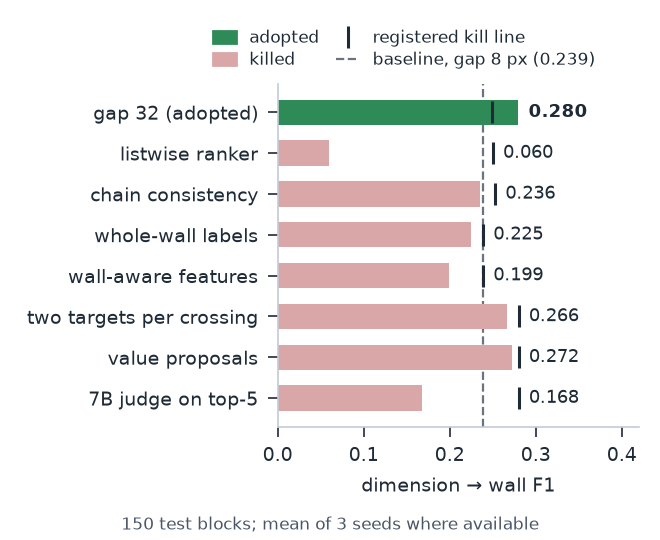}
\caption{Eight pre-registered variants of the dimension matcher on the 150 test blocks (seed means): one adopted, seven killed at their kill lines; scores as recorded at decision time, on the earlier targets (the adopted variant retrained on the revised targets scores 0.331). Their reproduction on the development blocks is in Table~\ref{tab:rm14}.}
\label{fig:attempts}
\end{figure}

The dimension-matcher attempts and the candidate ceiling are shown in Figs.~\ref{fig:attempts} and~\ref{fig:ceiling}. \textbf{Further results.} Resolution explains the 32B's sheet tier (development split: callouts 0.033 to 0.248 at 4\,MP; tags 0.009), not its CAD tier; per-text crops were not tried. For tags the detector architecture and input resolution were the pipeline's limit: a Faster R-CNN at 1{,}333\,px nearly doubles the CenterNet score (0.319 to 0.598) and five times more training blocks add 0.016. On exact vector primitives with layer roles the dimension linker reaches 0.522, and 0.160 without the roles, so its loss is raster geometry and, within it, telling dimension lines from walls (oracle rows of Table~\ref{tab:task2}); the linker takes the nearest primitive, in file order at a corner, so on the revised targets this is a reference, not an upper bound (0.813 on the earlier targets, whose convention it follows). SymPointV2 finds 0.98 of the tagged instances, so the tag oracle (0.710, precision 1.0, recall 0.55) bounds the linker, not the front end, and the fine-tuned 32B legitimately exceeds it. Restricting T0 to the 230 links with an agreed box moves every system by at most 0.06, while T1 on the same links adds 0.26--0.42 to the region-drawing and figure-trained systems and nothing to the cell-trained ones. GPT-5.5 favours its own boxes as a region drawer (0.816 under its own tier, 0.681 under the 32B's); the 32B does not (0.686 under its own, 0.736 under GPT-5.5's). Of Astra's 135 false-positive callout sources without the sheet index, 57 sit on bubbles the derivation dropped as non-resolving (an unaudited verdict), each with that bubble's own reading; without them its precision would be 0.874 instead of 0.800 (with the index 8 of 65, 0.905 instead of 0.893; the hybrid pipeline 7--9 per seed, 0.942--0.968 instead of 0.925--0.954). The test filter thus decides part of the precision gap at the source end.

\section{Dimension ceiling}

For 37\,\% of covered dimension texts the raster line detector produces no candidate; for 28\,\% a ground-truth wall is unreachable from any detected segment; for 22\,\% both walls are reached but never paired (this split is from the earlier gap-8 run on 380 texts and the earlier targets; the figure uses the 375-text candidate dump and the revised targets); the correct pair is in the list for 128 of 375 texts (34\,\%) after the 32-px extension, and the scorer's top-ranked pair is correct for 84 texts (22\,\%). Doubling the list leaves the score unchanged, and a VLM judge shown the top-5 pairs abstains on 96\,\% of texts.

\section{Pre-registered predictions and kill lines}
The 158 registered items with their outcomes are listed in the released record (one row per prediction with the deciding number and its source; the record is a dated file in the repository, not externally timestamped). Each item is counted once: held 54, falsified 39, held in one part and failed in another 16, exceeded its band 5, kill line fired 14 (12 of them on a falsified prediction), kill line not fired 17, not tested 11, confounded 1, no registered band 1. Among the falsified: the synthetic tier's dimension ceiling ($\geq 0.90$ predicted, 0.507 obtained, 0.000 transfer to real); the registered 95\,\% pass-rate rule of the derivation (85, 94 and 77\,\% obtained); GPT-5.5 at or below 0.10 on every type (0.187 / 0.443 / 0.437 under the earlier rule); CenterNet at five times the data (0.471 detector F1 against 0.46); the value-driven candidate stage (coverage 0.416 against $\geq 0.60$); two-model agreement on 60--80\,\% of figures (52\,\%). Among the exceeded: the hybrid under GPT-5.5's figure tier (0.60--0.75 predicted, 0.816) and our end-to-end under it (0.45--0.60 predicted, 0.616).

\section{Leakage analysis}
\begin{table}[h]
\centering\small
\setlength{\tabcolsep}{3pt}
\resizebox{\columnwidth}{!}{\begin{tabular}{@{}llcccc@{}}
\toprule
System & type & all 150 & same-drawing 55 & disjoint 95 & gap 95 $-$ 55 \\
\midrule
GPT-5.5 zero-shot$^{\ddagger}$ & measures & 0.101 & 0.165 & 0.065 & -0.100 \\
GPT-5.5 zero-shot$^{\ddagger}$ & tags & 0.443 & 0.446 & 0.441 & -0.005 \\
GPT-5.5 zero-shot, scale given (measures)$^{\ddagger}$ & measures & 0.137 & 0.233 & 0.087 & -0.146 \\
Qwen2.5-VL 7B fine-tuned, both tiers & tags & 0.691 & 0.693 & 0.690 & -0.003 \\
Qwen2.5-VL 7B fine-tuned, CAD only & tags & 0.687 & 0.719 & 0.668 & -0.051 \\
Qwen3-VL 32B fine-tuned & measures & 0.056 & 0.055 & 0.057 & +0.002 \\
Qwen3-VL 32B fine-tuned & tags & 0.736 & 0.719 & 0.747 & +0.028 \\
SymPointV2 spotter + linker, rendered text$^{\dagger}$ & tags & 0.722 & 0.756 & 0.701 & -0.055 \\
Pipeline tags, CenterNet v5, Florence text & tags & 0.319 & 0.349 & 0.301 & -0.048 \\
Pipeline tags, Faster R-CNN, Florence text & tags & 0.598 & 0.647 & 0.568 & -0.079 \\
Pipeline tags, Faster R-CNN, rendered text & tags & 0.714 & 0.764 & 0.681 & -0.083 \\
Pipeline dimensions, raster-only, whole walls, gap 32, threshold on 56 blocks & measures & 0.331 & 0.315 & 0.340 & +0.025 \\
Pipeline dimensions, raster-only, whole walls, gap 8, threshold on 56 blocks & measures & 0.274 & 0.289 & 0.266 & -0.023 \\
Pipeline dimensions, raster-only, whole walls, pilot threshold & measures & 0.237 & 0.272 & 0.218 & -0.054 \\
Pipeline dimensions, SVG-assisted, as linked (old row) & measures & 0.134 & 0.210 & 0.091 & -0.119 \\
\bottomrule
\end{tabular}
}
\caption{Same-drawing (55) against drawing-disjoint (95) test blocks under the frozen scorer, seed means; arms at zero on all sets omitted.}
\label{tab:leak}
\end{table}
Table~\ref{tab:leak} gives every CAD arm on the 55 blocks whose drawing is in the 2{,}000-block training export and the 95 whose drawing is not. Every trained tag detector scores lower on the disjoint blocks (0.05--0.08) and the retrained dimension pipeline is not lower at gap 32 ($+0.025$; $-0.023$ at gap 8), the fine-tuned 32B, the both-tier 7B and GPT-5.5 are flat on tags (the CAD-only 7B is $-0.051$), and GPT-5.5 is lower on dimensions by 0.10 without having trained on any block. Retraining the symbol detector on the 1{,}690 training blocks that share no drawing with the test set gives 0.598 $\pm$ 0.002 against 0.598 $\pm$ 0.004, with the same-drawing blocks still at 0.635 against 0.574, so the gap is block difficulty. Removing the seven blocks of the 95 that share a drawing with the development blocks gives 0.338 $\pm$ 0.009 against 0.340 $\pm$ 0.007 for dimensions and 0.557 against 0.568 for pipeline tags.

Seven of the 95 share a drawing with the 56 development blocks on which the pipeline's pair threshold was chosen; removing them moves the pipeline by $-0.002$ on dimensions and $-0.011$ on tags. The 95 drawing-disjoint blocks were made primary on 20 October 2026, after the detector and GPT-5.5 results and before the GPT-6 Astra runs and the revisions of the dimension targets. Paired differences, pipeline minus Astra given the scale: $-0.052$ [$-0.141$, 0.047] on the 150 blocks and $-0.008$ [$-0.133$, 0.106] on the 95; pipeline minus GPT-5.5 given the scale: $+0.194$ [0.121, 0.261] and $+0.253$ [0.168, 0.345].

\section{A format-neutral dimension metric}
Table~\ref{tab:rm17} gives the dimension scores under the centre rule and the paired differences.
\begin{table}[h]
\centering\small
\setlength{\tabcolsep}{3pt}
\resizebox{\columnwidth}{!}{\begin{tabular}{@{}lcccc@{}}
\toprule
Arm (dimensions) & axis, 150 & centre, 150 & axis, 95 & centre, 95 \\
\midrule
Qwen2.5-VL 72B zero-shot$^{\dagger}$ & 0.005 & 0.005 & 0.008 & 0.008 \\
Qwen3-VL 235B zero-shot (1.6 MP)$^{\dagger}$ & 0.010 & 0.010 & 0.000 & 0.000 \\
GPT-5.5 zero-shot$^{\ddagger}$ & 0.101 & 0.282 & 0.065 & 0.302 \\
GPT-5.5 zero-shot, scale given$^{\ddagger}$ & 0.137 & 0.337 & 0.087 & 0.352 \\
Qwen2.5-VL 7B fine-tuned, both tiers & 0.014 & 0.024 & 0.005 & 0.016 \\
Qwen3-VL 32B fine-tuned & 0.056 & 0.128 & 0.057 & 0.149 \\
Pipeline dimensions, gap 32 & 0.331 & 0.383 & 0.340 & 0.392 \\
GPT-6 Astra zero-shot$^{\ddagger}$ & 0.353 & 0.611 & 0.284 & 0.619 \\
GPT-6 Astra zero-shot, scale given$^{\ddagger}$ & 0.384 & 0.606 & 0.348 & 0.626 \\
pipeline $-$ GPT-5.5 + scale, axis, 95 blocks & $+0.253$ & [+0.168, +0.345] &  &  \\
pipeline $-$ GPT-5.5 + scale, centre, 150 blocks & $+0.046$ & [-0.027, +0.117] &  &  \\
pipeline $-$ GPT-5.5 + scale, centre, 95 blocks & $+0.040$ & [-0.051, +0.137] &  &  \\
pipeline $-$ Astra + scale, centre, 95 blocks & $-0.236$ & [-0.322, -0.151] &  &  \\
\bottomrule
\end{tabular}
}
\caption{Dimension F1 (covered links) under the frozen axis rule and under a centre rule that accepts a predicted element box whose centre lies within 24\,px of the ground-truth line and within its extent $\pm$ 24\,px, with no thickness, orientation or length limit; all else unchanged. Arms scoring 0.000 under both rules (Qwen2.5-VL-7B and Qwen3-VL-32B zero-shot) are omitted. Bottom rows: paired block-bootstrap differences (the 1{,}000 block resamples behind every CAD interval in the paper).}
\label{tab:rm17}
\end{table}
The frozen rule accepts a predicted box of any thickness up to 80\,px as the line along its longer side, but requires it to overlap at least half of the ground-truth line. On the 150 blocks, 297 of the 532 ends GPT-5.5 predicts given the scale centre on the right line; of those, 153 cover less than half of it and 120 pass; the pipeline's lines fail that clause 8 times against 225 passes. The centre rule was chosen after the results, uses one tolerance and credits fragments and oversized boxes; it bounds the effect of the whole-element requirement and does not replace the frozen rule. Under the centre rule GPT-5.5 given the scale rises from 0.087 to 0.352 on the 95 blocks and the pipeline from 0.340 to 0.392, so the pipeline's dimension margin over GPT-5.5 is a margin in boxing the whole element, not in finding it; over Astra it has none under either rule.

The axis criterion replaced fragment credit as the primary dimension rule on 20 October 2026, after results under fragment credit existed.

\textbf{A learned line detector.} HAWPv3~\cite{hawp}, off the shelf (the released ImageNet checkpoint, never trained on drawings), replaced LSD as the segment generator, everything else as the headline chain; the pair scorer was retrained and its threshold reselected on the 56 development blocks, the role classifier was not retrained. Of six registered variants (whole image at 512\,px, 1{,}024- or 512-px tiles, two score thresholds) the best on the training blocks, 1{,}024-px tiles each resized to the model's 512-px input (half resolution; native-resolution 512-px tiles reach 38 of 201), reaches the correct pair for 51 of the 244 covered texts that get any candidate, against 108 of 312 for LSD (each detector yields its own candidate set, so the denominators differ); on the test blocks it scores 0.134 $\pm$ 0.014 on the 150 and 0.117 on the 95 on the revised targets (the LSD chain with the same pre-revision training 0.288, 0.293), so the registered kill line ($\geq 0.300$) fires.

\section{Further intervals, effective sizes and target classes}\label{sec:suppl_extra}
\textbf{Oracles} (block bootstrap): tags with roles 0.710 [0.63, 0.78] on the 95 blocks (0.752 [0.69, 0.80] on the 150); dimensions on exact vector primitives 0.522 [0.40, 0.64] with layer roles and 0.160 [0.08, 0.25] without (0.497 and 0.159 on the 150; the linker takes the nearest primitive, in file order at a corner, so on the revised targets these are references, not bounds). \textbf{T2 both ends} (project-cluster bootstrap, 434 links): two-call 32B 0.189 [0.12, 0.26] and GPT-5.5 0.350 [0.29, 0.47]; cell-trained localiser 0.616 [0.45, 0.72], 737-box 0.653 [0.51, 0.74], 2{,}012-box 0.768 [0.63, 0.85], RT-DETR 0.573 [0.44, 0.66], OCR pipeline 0.519 [0.34, 0.70]; GPT-5.5 region 0.816 [0.70, 0.87], 32B region 0.736 [0.62, 0.81]. \textbf{Effective sizes}: the 552 test callouts come from 20 projects with 2 to 121 links each (median 12; the two largest hold 21.9\,\% and 16.5\,\%), a Kish effective number of 8.3 projects, which is why the sheet intervals are wide; the 404 scored dimensions on the 150 blocks have a Kish effective number of 64 blocks (40 on the 95), the 219 tags 68 (45). \textbf{Dimension targets} by the layer of the target primitive, over the 15{,}114 ends of the 7{,}557 test links (manifest targets, file-order corner choice): walls 44.0\,\%, grid axes 35.2\,\%, windows 6.2\,\%, doors 2.8\,\%, curtain walls 0.6\,\%, columns 0.4\,\%, other layers 10.7\,\% (150 blocks: 47.5, 27.4, 9.3, 4.5\,\% for the first four). \textbf{Coverage}: 41\,\% of test tag texts (3{,}607 of 8{,}793), 49\,\% on the 150 blocks and 50\,\% (138 of 276) on the 95 have a passing link. \textbf{Failing callouts}: of 1{,}996, 1{,}365 name a sheet of the set that lacks the detail and 631 a sheet that is not in the set.

\section{Texts the rules do not cover}
\label{sec:uncovered}
Covered-only scoring ignores texts without a passing link. On the 150 test blocks 219 of 448 tag texts (48.9\,\%) and 404 of 2{,}127 dimension texts (19.0\,\%; 422 of 2{,}194 when repeated texts are counted separately) are covered. Split-wide, 14\,\% of dimension texts have a passing link (15\,\% before the value test, 10\,\% on the 20 pilot blocks); the test blocks are higher because they were drawn from blocks with tested links. The rule's own diagnostics say why the rest drop out. For dimensions (1{,}772 texts, repeated texts counted separately): no target element within 3 units of an extension line's end 42.9\,\%, no dimension line 26.5\,\%, no extension line 15.0\,\%, a link found by the revised rule but not in the scored set 8.9\,\% (counted per candidate text before the value test, so not the 134 tested links of Sec.~\ref{sup:rules}), an end at the block edge 4.2\,\%, both ends on one element 1.5\,\%, and the value test 1.0\,\%. For tags (229): a prefix outside the door and window lists 37.1\,\%, no matching symbol within 3 units 34.5\,\%, a symbol cut by the block edge 16.2\,\%, the width test 6.1\,\%, two equally near symbols 3.9\,\%, combination codes 2.2\,\%. The objective tests thus remove little; the geometric rules decide coverage.

A random sample of 40 uncovered dimension and 40 uncovered tag texts from the 95 drawing-disjoint blocks was classified in one visual pass by the AI assistant, not checked by a human. By that pass 20 dimension texts (50\,\%; 14 of 40, 35\,\%, without 6 low-confidence calls) and 27 tag texts (67.5\,\%) have a target a reader would mark, 1 each fails a test for a real reason, 3 and 5 are not links of the type, and 16 and 7 cannot be judged from the crop. Typical misses are fire-door codes written as three texts (FM, a fire class, the digits), prefixes such as ZC, PM and FMC that are not in the lists, and chain-dimension ticks that stop short of a window jamb. The scored links are therefore a subset of the real ones, biased towards the cases the rules can resolve.

\section{Dimension-matcher decisions on the development blocks}\label{sec:matcherdev}
\begin{table}[h]
\centering\small
\setlength{\tabcolsep}{3pt}
\resizebox{\columnwidth}{!}{\begin{tabular}{@{}lcccc@{}}
\toprule
Variant (control) & dev F1 & dev control & passes on dev & on test \\
\midrule
gap 32 (gap 8), adopted & 0.308\,{\scriptsize$\pm$}0.005 & 0.290\,{\scriptsize$\pm$}0.001 & yes ($+0.018$) & yes ($+0.041$) \\
chain consistency $\beta 2\gamma 4$ (gap 8) & 0.289\,{\scriptsize$\pm$}0.003 & 0.290\,{\scriptsize$\pm$}0.004 & no ($-0.000$) & no ($+0.003$) \\
whole-wall labels (gap 8) & 0.282\,{\scriptsize$\pm$}0.010 & 0.290\,{\scriptsize$\pm$}0.001 & no ($-0.008$) & no ($-0.014$) \\
wall features $+$ pruning (gap 8) & 0.258\,{\scriptsize$\pm$}0.000 & 0.290\,{\scriptsize$\pm$}0.001 & no ($-0.032$) & no ($-0.040$) \\
two targets per crossing (gap 32) & 0.343\,{\scriptsize$\pm$}0.021 & 0.308\,{\scriptsize$\pm$}0.005 & yes ($+0.035$) & no ($-0.014$) \\
$+$ value proposals (gap 32) & 0.345\,{\scriptsize$\pm$}0.016 & 0.308\,{\scriptsize$\pm$}0.005 & yes ($+0.037$) & no ($-0.010$) \\
$+$ extended sweep (gap 32) & 0.348\,{\scriptsize$\pm$}0.013 & 0.308\,{\scriptsize$\pm$}0.005 & yes ($+0.040$) & no ($-0.008$) \\
listwise ranker, registered rule (gap 8) & 0.127\,{\scriptsize$\pm$}0.055 & 0.290\,{\scriptsize$\pm$}0.004 & no ($\leq 0.25$) & no (0.060) \\
listwise ranker, pos-weight 5 (gap 8) & 0.313\,{\scriptsize$\pm$}0.020 & 0.290\,{\scriptsize$\pm$}0.004 & yes & no (0.191) \\
7B judge on top-5 (gap 32) & not rerun & -- & -- & no (0.168) \\
\bottomrule
\end{tabular}
}
\caption{The registered dimension-matcher variants rerun on the 56 development blocks (18 pilot, 38 held-out) with the checkpoints that produced the test numbers, three seeds, frozen scorer, registered kill lines applied to the development means. The development arms read EasyOCR text (no Florence cache exists for those blocks) and the scorer thresholds were chosen on these blocks, so absolute values are not comparable with the test column. Both columns are scores recorded at decision time, on the targets before the corner correction.}
\label{tab:rm14}
\end{table}
The adoption and four of the seven registered kills reproduce on the development blocks; two kills (two targets per crossing, with and without value proposals) do not, the 7B judge was not rerun, and an extended threshold sweep and a post-hoc ranker variant also pass on development. The test-block decisions stand in the paper; the development result shows that the test blocks were, for those four variants, the deciding evidence.

\section{Transfer across tiers}
\begin{figure}[h]
\centering
\includegraphics[width=\linewidth]{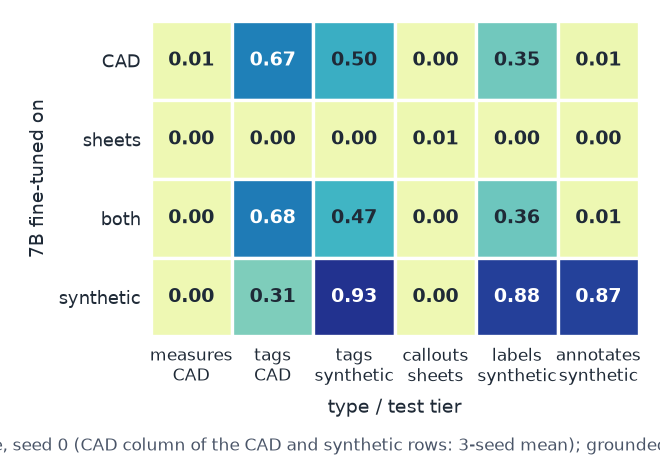}
\caption{Train-tier $\times$ test-tier transfer of one 7B fine-tuning recipe; seed 0, except the CAD-test column of the CAD- and synthetic-trained rows (three-seed means). Each type scores only on its own tier except \type{tags}, which transfers across the shared code scheme at about half strength; the answer schema transfers to an unseen relation (room name $\to$ room, 0.347 from CAD-only training).}
\label{fig:transfer}
\end{figure}

Figure~\ref{fig:transfer} shows how one fine-tuning recipe transfers between the three tiers.

\section{Task 2: intervals on the 150 blocks and precision / recall on the 95}
Table~\ref{tab:task2_ci150} completes Table~\ref{tab:task2} with the 150-block intervals.
\begin{table*}[h]
\centering\small
\setlength{\tabcolsep}{4pt}
\resizebox{\textwidth}{!}{\begin{tabular}{@{}lcccc@{}}
\toprule
System & dims 150 [CI] & dims P / R, 95 & tags 150 [CI] & tags P / R, 95 \\
\midrule
Qwen2.5-VL 72B zero-shot$^{\dagger}$ & 0.005\,{\scriptsize [0.00, 0.02]} & 0.20 / 0.00 & -- & -- \\
Qwen3-VL 32B zero-shot (4 MP)$^{\dagger}$ & -- & -- & 0.009\,{\scriptsize [0.00, 0.03]} & 0.00 / 0.00 \\
Qwen3-VL 235B zero-shot (1.6 MP)$^{\dagger}$ & 0.010\,{\scriptsize [0.00, 0.03]} & 0.00 / 0.00 & 0.043\,{\scriptsize [0.01, 0.08]} & 0.30 / 0.02 \\
GPT-5.5 zero-shot$^{\ddagger}$ & 0.101\,{\scriptsize [0.05, 0.16]} & 0.08 / 0.05 & 0.443\,{\scriptsize [0.34, 0.54]} & 0.63 / 0.34 \\
GPT-5.5 zero-shot, scale given (measures)$^{\ddagger}$ & 0.137\,{\scriptsize [0.08, 0.20]} & 0.11 / 0.07 & -- & -- \\
Qwen2.5-VL 7B fine-tuned, both tiers & 0.014\,{\scriptsize [0.00, 0.03]} & 0.00--0.05 / 0.00--0.00 & 0.691\,{\scriptsize [0.64, 0.74]} & 0.89--0.92 / 0.54--0.57 \\
Qwen2.5-VL 7B fine-tuned, CAD only & 0.015\,{\scriptsize [0.00, 0.03]} & 0.00--0.08 / 0.00--0.01 & 0.687\,{\scriptsize [0.63, 0.74]} & 0.85--0.93 / 0.51--0.55 \\
Qwen3-VL 32B fine-tuned & 0.056\,{\scriptsize [0.03, 0.09]} & 0.09--0.20 / 0.03--0.05 & 0.736\,{\scriptsize [0.68, 0.79]} & 0.89--0.95 / 0.61--0.65 \\
SymPointV2 spotter + linker, rendered text$^{\dagger}$ & -- & -- & 0.722\,{\scriptsize [0.66, 0.78]} & 0.99 / 0.54 \\
Pipeline tags, CenterNet v5, Florence text & -- & -- & 0.319\,{\scriptsize [0.25, 0.38]} & 0.77--0.96 / 0.17--0.20 \\
Pipeline tags, Faster R-CNN, Florence text & -- & -- & 0.598\,{\scriptsize [0.53, 0.67]} & 0.98--1.00 / 0.40--0.40 \\
Pipeline tags, Faster R-CNN, rendered text & -- & -- & 0.714\,{\scriptsize [0.65, 0.77]} & 0.99--1.00 / 0.51--0.52 \\
Pipeline dimensions, raster-only, whole walls, gap 32, threshold on 56 blocks & 0.331\,{\scriptsize [0.26, 0.41]} & 0.53--0.66 / 0.23--0.25 & -- & -- \\
Pipeline dimensions, raster-only, whole walls, gap 8, threshold on 56 blocks & 0.274\,{\scriptsize [0.20, 0.34]} & 0.41--0.51 / 0.17--0.19 & -- & -- \\
Pipeline dimensions, raster-only, whole walls, pilot threshold & 0.237\,{\scriptsize [0.17, 0.30]} & 0.35--0.40 / 0.15--0.15 & -- & -- \\
Pipeline dimensions, SVG-assisted, as linked (old row) & 0.134\,{\scriptsize [0.09, 0.19]} & 0.15--0.17 / 0.06--0.07 & -- & -- \\
Qwen3-VL 30B-A3B zero-shot (1.6 MP)$^{\dagger}$ & 0.005\,{\scriptsize [0.00, 0.02]} & 0.00 / 0.00 & 0.042\,{\scriptsize [0.01, 0.08]} & 0.25 / 0.01 \\
GPT-6 Astra zero-shot$^{\ddagger}$ & 0.353\,{\scriptsize [0.26, 0.44]} & 0.28 / 0.28 & 0.794\,{\scriptsize [0.72, 0.86]} & 0.95 / 0.67 \\
GPT-6 Astra zero-shot, scale given$^{\ddagger}$ & 0.384\,{\scriptsize [0.29, 0.47]} & 0.35 / 0.34 & -- & -- \\
\bottomrule
\end{tabular}
}
\caption{Every CAD arm with a non-zero score: covered-only F1 on the 150 blocks with its block-bootstrap 95\,\% interval, and covered-only precision / recall on the 95 drawing-disjoint blocks (range over seeds).}
\label{tab:task2_ci150}
\end{table*}

\section{Further zero-shot arms, full-image and text-only scores}
Tables~\ref{tab:zeroshot_extra} and~\ref{tab:fullimage} give the remaining zero-shot arms and the full-image scores.
\begin{table}[h]
\centering\small
\setlength{\tabcolsep}{3pt}
\resizebox{\columnwidth}{!}{\begin{tabular}{@{}llcccc@{}}
\toprule
Open model, zero-shot & pixel budget & dims 150 & tags 150 & dims 95 & tags 95 \\
\midrule
Qwen3-VL 30B-A3B (1.6 MP) & 1.6 MP & 0.005\,{\scriptsize[0.00, 0.02]} & 0.042\,{\scriptsize[0.01, 0.08]} & 0.000\,{\scriptsize[0.00, 0.00]} & 0.027\,{\scriptsize[0.00, 0.07]} \\
\bottomrule
\end{tabular}
}
\caption{Open models prompted zero-shot that are not in Table~\ref{tab:task2}, frozen protocol, with block-bootstrap intervals; arms scoring 0.000 in every column are omitted.}
\label{tab:zeroshot_extra}
\end{table}
\begin{table*}[h]
\centering\small
\setlength{\tabcolsep}{4pt}
\resizebox{\textwidth}{!}{\begin{tabular}{@{}lcccccc@{}}
\toprule
System & dims full F1 (P / R) & dims covered & dims text-only & tags full F1 (P / R) & tags covered & tags text-only \\
\midrule
GPT-5.5 zero-shot$^{\ddagger}$ & 0.026 (0.02 / 0.08) & 0.101 & 0.801 & 0.200 (0.14 / 0.35) & 0.443 & 0.723 \\
GPT-5.5 $+$ scale$^{\ddagger}$ & 0.036 (0.02 / 0.11) & 0.137 & 0.794 & -- & -- & -- \\
Qwen3-VL-235B zero-shot$^{\dagger}$ & 0.007 (0.01 / 0.01) & 0.010 & 0.029 & 0.016 (0.01 / 0.02) & 0.043 & 0.112 \\
Qwen3-VL-30B-A3B zero-shot$^{\dagger}$ & 0.002 (0.00 / 0.00) & 0.005 & 0.155 & 0.021 (0.02 / 0.02) & 0.042 & 0.144 \\
Qwen2.5-VL-7B LoRA, both tiers & 0.011 (0.02 / 0.01) & 0.014 & 0.165 & 0.487 (0.43 / 0.56) & 0.691 & 0.770 \\
Qwen3-VL-32B LoRA & 0.036 (0.04 / 0.04) & 0.056 & 0.380 & 0.525 (0.46 / 0.61) & 0.736 & 0.786 \\
Pipeline dims, gap 32 & 0.226 (0.23 / 0.23) & 0.331 & 0.547 & -- & -- & -- \\
Pipeline dims, gap 8 & 0.187 (0.19 / 0.19) & 0.274 & 0.547 & -- & -- & -- \\
Pipeline tags, Faster R-CNN, Florence & -- & -- & -- & 0.409 (0.39 / 0.43) & 0.598 & 0.611 \\
Pipeline tags, rendered text & -- & -- & -- & 0.516 (0.48 / 0.56) & 0.714 & 0.733 \\
SymPointV2 $+$ linker$^{\dagger}$ & -- & -- & -- & 0.515 (0.47 / 0.57) & 0.722 & 0.745 \\
GPT-6 Astra zero-shot$^{\ddagger}$ & 0.113 (0.07 / 0.35) & 0.353 & 0.996 & 0.395 (0.28 / 0.69) & 0.794 & 0.856 \\
GPT-6 Astra $+$ scale$^{\ddagger}$ & 0.124 (0.07 / 0.38) & 0.384 & 0.993 & -- & -- & -- \\
\bottomrule
\end{tabular}
}
\caption{150 CAD test blocks, seed means: full-image grounded F1 (every prediction scored; a prediction on a text with no passing link is a false positive, so its precision is a lower bound), the covered-only F1 of Table~\ref{tab:task2}, and text-only F1 (source string and box, target ignored), per type. On the 95 drawing-disjoint blocks the full-image tag F1 is 0.395 for Astra, 0.541 for the fine-tuned 32B and 0.395 for the pipeline (Astra $-$ 32B $-0.147$ [$-0.235$, $-0.060$], Astra $-$ pipeline $+0.001$ [$-0.10$, 0.10]); the 32B was trained on derived links and so learned which texts the rule covers, which favours it here.}
\label{tab:fullimage}
\end{table*}

\section{Compute}
\label{sec:compute}
Table~\ref{tab:compute} lists what the systems cost to train and run, from our logs and run notes. Times are wall-clock on a shared server and so upper bounds; peak memory, the server's price and several inference times were not recorded, and the GPT-5.5 runs have token counts but no price. Every on-premise system trains in hours on one to three H100 GPUs; we make no claim that on-premise use is cheaper per drawing.
\begin{table}[h]
\centering\small
\setlength{\tabcolsep}{3pt}
\resizebox{\columnwidth}{!}{%
\begin{tabular}{@{}llll@{}}
\toprule
System & Hardware & Training & Inference \\
\midrule
Qwen3-VL-32B LoRA (tags) & 2--3 H100 & 5.7\,h per seed & 1.7\,h / 300 calls \\
Qwen2.5-VL-7B LoRA (CAD) & 1 H100 & 20{,}306--22{,}946\,s per seed & 1{,}142\,s / 356 calls \\
Callout pipeline & M3 laptop + H100 & 1{,}500\,s detector, 1{,}341\,s reader & 6\,min / 1{,}202 crops \\
Dimension pipeline & M3 laptop + H100 & 22\,min for 3 seeds & 55\,s per block (text stage) \\
Faster R-CNN detector & 1 H100 & 4{,}814--4{,}852\,s per seed & not recorded \\
GPT-5.5 (API) & -- & -- & 715\,s / 356 calls; 11.41\,M prompt tokens \\
GPT-6 Astra (API) & -- & -- & 2{,}314\,s / 688 single calls; about \$78 \\
\bottomrule
\end{tabular}}
\caption{Compute record. Training times of the 32B are run notes; the others are logged. API rows cover the single-call arms only (Astra's 401 stage-2 calls cost about \$54 more; GPT-5.5's labelling and region calls are not counted). API inference times include network latency.}
\label{tab:compute}
\end{table}

\section{Benchmark counts}
Table~\ref{tab:counts} gives the links per tier, type and split.
\begin{table}[h]
\centering\small
\setlength{\tabcolsep}{3pt}
\resizebox{\columnwidth}{!}{\begin{tabular}{@{}llrrrll@{}}
\toprule
Tier & Type & Train & Val & Test & Objective test & Pre-filter pass rate \\
\midrule
CAD, real & measures & 11769 & -- & 7557 & value $=$ span $\times$ scale $\pm$\,3\,\% & 93\,\% (pilot 85\,\%) \\
CAD, real & tags & 6279 & -- & 3607 & code width $=$ drawn width $\pm$\,12\,\% & 90\,\% (pilot 94\,\%) \\
Sheets, real & refers\_to & 940 & 198 & 552 & sheet exists and holds detail $n$ & 46\,\% pooled \\
Synthetic & tags & 7930 & -- & 2678 & by construction (tests re-run) & 100\,\% \\
Synthetic & labels & 2777 & -- & 968 & by construction & 100\,\% \\
Synthetic & annotates & 889 & -- & 301 & by construction & 100\,\% \\
\emph{Synthetic, stress} & \emph{measures} & 8207 & -- & 2889 & by construction; outside the evaluation & 100\,\% \\
\bottomrule
\end{tabular}
}
\caption{Objectively tested links per tier, type and split (manifest v1.3), the objective test, and the pre-filter pass rate on the test split (pilot in parentheses). The five link types sum to 46{,}445; the released manifest also holds 63 training-only tag-to-schedule links from one project (46{,}508). The synthetic \type{measures} stress row is outside the evaluation.}
\label{tab:counts}
\end{table}

\section{Release and licences}
Derived links, splits, flags, scorer, prompts, reference systems, raw outputs, the harness that builds every closed-model request and the audit tool are released: annotations CC~BY-NC-SA~4.0, code MIT, the ResPlan-based tier CC~BY~4.0. FloorPlanCAD drawings are not redistributed; we ship block identifiers and a script that rebuilds our renders from the official archive. The bid-set PDFs are public agency documents with no stated licence; we ship a URL manifest and the derivation script, and page renders only after the AEC-Bench authors' written permission, which is pending; a withdrawn set is reproducible only while its URL resolves. Reproduced sheets here have their title blocks removed; firms were not contacted, and the sets were not screened for sensitive facilities beyond being public bid documents.

\section{Human audit: protocol and results}
\label{sec:audit}
\textbf{Protocol.} An annotator judges each derived link as correct, wrong source, wrong target, not a link, or unsure, one link per image with the source in red and the derived target in green, independently of the others. The planned sample was 290 \type{measures} of 404, all 219 \type{tags}, all 552 callout source ends, all 230 agreed figure boxes, 50 \type{labels} and 50 \type{annotates} (1{,}391 images), two annotators on every image, and a type below 0.80 precision was to be withheld. Precision is the share of links that every annotator marks correct, among links on which no annotator is unsure, with an image-level bootstrap interval.

\textbf{What was done.} The 1{,}391 images were built before the dimension targets were revised. Of them 886 were judged with 925 answers by five people; one annotator gave 863 of the answers, and 37 images have two or more annotators, who agree on 19. The dimension links were then judged again on the scored targets through a chat bot: three annotators each judged 366 of the 404 scored links, 351 shown with the scored targets and 15 with one end re-derived. The other 38 were not shown: a check made after the scores were frozen finds that for 53 of the 404 links a target line is not parallel to its extension line within 10$^\circ$; a search along the extension axis re-derives 15 and finds no line for 38, which stay in the scored set. The recall audit was not run. Table~\ref{tab:audit} gives the results. Only test-split samples were judged; training, pilot and bulk links are unaudited, and the released dimension links outside the 404 scored ones (training links and the test-split manifest) follow the earlier targets that the first, one-annotator pass rejected (0.189).

\begin{table}[h]
\centering\small
\setlength{\tabcolsep}{3pt}
\resizebox{\columnwidth}{!}{%
\begin{tabular}{@{}llrrl@{}}
\toprule
Link kind & Ann. & Judged & Decided & Precision [95\,\% CI] \\
\midrule
\type{measures}, scored targets & 3 & 351 / 404 & 290 & 0.955 [0.931, 0.976] \\
callout source $\to$ sheet & 1 & 358 / 552 & 353 & 0.949 [0.926, 0.972] \\
agreed figure box & 1 & 142 / 230 & 130 & 0.846 [0.785, 0.900] \\
\type{annotates} (synthetic) & 1 & 33 / 50 & 32 & 0.750 [0.594, 0.906] \\
\type{labels} (synthetic) & 1 & 35 / 50 & 35 & 0.686 [0.514, 0.829] \\
\type{tags} & 1 & 136 / 219 & 133 & 0.195 [0.128, 0.263] \\
\midrule
\type{measures}, earlier targets & 1 & 182 / 290 & 175 & 0.189 [0.137, 0.251] \\
\bottomrule
\end{tabular}}
\caption{Human audit. Ann.: annotators on every judged image (rows with 1: one annotator gave 863 of 925 answers; a few images have a second). Decided: images on which no annotator is unsure. Precision: share of decided images that every annotator marks correct.}
\label{tab:audit}
\end{table}

\textbf{Dimensions.} On the 351 links shown with the scored targets all three annotators mark 277 of the 290 decided links correct. Counting an unsure answer as not correct gives 0.789 [0.744, 0.835]; no annotator rejects 326 of the 351 (0.929), 25 have at least one rejection and 3 are rejected by every annotator who decided. On the 95 drawing-disjoint blocks the precision is 0.963 [0.932, 0.984]; this includes the 15 links judged with a re-derived end, which are scored with their original targets. The pass was fast: the median time between two answers is 3, 3 and 5\,s per annotator, and the annotators rarely reject the same links (raw agreement 0.82--0.85, Cohen's $\kappa$ 0.09--0.23, with 90\,\% of all answers ``correct''); no annotator left a note. The images with the earlier targets, judged in a first pass by one annotator, were rejected: 0.189, with 140 of 195 answers ``not a link''; 90 of those 182 links have a different target in the scored labels and 18 are among the 38 above. The 74 links whose target did not change got 32 correct and 39 ``not a link'' in that pass, against almost all correct in the later one; the two passes differ in image design (the later images mark each target end with a pointer dot), annotators and pace, and we cannot separate these causes.

\textbf{Sheet tier.} Callout sources: 335 of 353 decided links are correct; 10 of the 18 ``wrong target'' answers come from one annotator with 20 answers. Agreed figure boxes: 110 of 130; the 12 unsure answers all carry a note that the figure's title or part of the figure lies outside the box, so the weakness named by the annotators is the extent of the box.

\textbf{Types below the threshold.} \type{tags} (0.195; 106 of 140 answers ``not a link''; the same first pass and image design as the earlier dimension images), \type{labels} (0.686) and \type{annotates} (0.750) fall below 0.80. Each rests on one annotator; four tag images have a second annotator, who agrees on one. The synthetic links hold by construction, and the tag labels were not changed after the images were built. By the registered rule these three types would be withheld. We do not treat one annotator's pass as settling this in either direction: the types are released flagged as unconfirmed until a second annotator has judged them, and every tag and synthetic score in this paper should be read with this caveat.

\end{document}